\documentclass[nopreprintline,final,5p,twocolumn,authoryear]{elsarticle}

\usepackage{amsmath}
\usepackage{amssymb}
\usepackage{booktabs}
\usepackage{multirow}
\usepackage{array}
\usepackage{graphicx}
\usepackage{xcolor}
\usepackage{siunitx}
\usepackage{lineno}
\usepackage[colorinlistoftodos,prependcaption]{todonotes}
\usepackage[hidelinks]{hyperref}
\usepackage{verbatim}
\usepackage{xspace}
\usepackage{tikz}
\usetikzlibrary{positioning,arrows.meta,fit,calc,backgrounds}
\usepackage[acronym]{glossaries}
\setacronymstyle{long-short}
\newacronym{mpc}{MPC}{model predictive control}
\newacronym{rl}{RL}{reinforcement learning}

\newcommand{\policyb}{\ensuremath{\pi_{\mathrm{blind}}}\xspace}
\newcommand{\policyc}{\ensuremath{\pi_{\mathrm{cond}}}\xspace}
\newcommand{\policyh}{\ensuremath{\pi_{\mathrm{hist}}}\xspace}
\newcommand{\policye}{\ensuremath{\pi_{\mathrm{est}}}\xspace}
\newcommand{\policycover}{\ensuremath{\pi_{\mathrm{cover}}}\xspace}
\newcommand{\policyrad}{\ensuremath{\pi_{\mathrm{rad}}}\xspace}
\newcommand{\policyboth}{\ensuremath{\pi_{\mathrm{both}}}\xspace}

\journal{Computers and Electronics in Agriculture}

\begin{document}

\begin{frontmatter}

  \title{Context-conditioned reinforcement learning for greenhouse climate control: When does conditioning on physical coefficients help?}

  \author[wur]{G\"{u}rkan Soykan\corref{cor1}}
  \ead{gurkan.soykan@wur.nl}
  \cortext[cor1]{Corresponding author}

  \author[wur,tue]{\"{O}nder Babur}
  \ead{onder.babur@wur.nl}

  \author[wur]{Qingzhi Liu}
  \ead{qingzhi.liu@wur.nl}

  \author[wur]{Bedir Tekinerdogan}
  \ead{bedir.tekinerdogan@wur.nl}

  \affiliation[wur]{organization={Information Technology Group, Wageningen University \& Research},
    addressline={Droevendaalsesteeg 4},
    postcode={6708 PB},
    city={Wageningen},
    country={The Netherlands}}

  \affiliation[tue]{organization={Department of Mathematics and Computer Science, Eindhoven University of Technology},
    postcode={5600 MB},
    city={Eindhoven},
    country={The Netherlands}}

  \begin{abstract}
    Greenhouses differ in physical coefficients that are largely constant within a season, so a controller trained for one greenhouse faces different dynamics in another.
    Single-glass covers, for instance, can have two to three times the heat-transfer coefficient of double-glass covers.
    Reinforcement learning studies that vary these coefficients treat them as parametric uncertainty and mostly resample them at every step without supplying their values to the policy.
    It remains unclear for which coefficients a policy gains from receiving the value as context, and whether the gain depends on how the coefficient varies.
    In a simulated lettuce greenhouse, we ranked its seven greenhouse coefficients with a model-based screen before training soft actor--critic policies with or without each coefficient in their observation.
    Conditioning gave a detectable return gain only for the two coefficients ranked highest, the cover heat-transfer coefficient and the radiative heat load.
    The cover coefficient was fixed within a season or resampled at every step, and evaluation used held-out weather years.
    With the coefficient fixed within a season, conditioning raised profit by 0.47\,EUR\,m$^{-2}$ per season, mainly through 8\,\% lower heating cost.
    With per-step resampling, conditioning made no statistically significant difference to profit.
    An online estimate from routine measurements kept profit statistically equivalent to that with the true value, whereas a policy receiving six hours of observations did not.
    For a policy that transfers between greenhouses without retraining, these simulation results suggest selecting the coefficient before training from the greenhouse model and holding it fixed within each training season.
  \end{abstract}


\end{frontmatter}

\section{Introduction}\label{sec:introduction}

Greenhouses grow crops largely independently of the outdoor climate and deliver high yields on limited land, which helps to meet a growing demand for food.
If past trends continue, global agricultural output is projected to rise by about 50\% between 2012 and 2050~\citep{fao2018}.
Greenhouse production depends on heating, CO$_2$ enrichment and ventilation, which make energy a major production cost of greenhouse horticulture~\citep{vanhenten1994thesis}.
Automatic controllers address this cost by cutting energy use and raising crop revenue while holding temperature, humidity and CO$_2$ within the climate bands the crop needs.
Such controllers matter more as the number of greenhouses grows while experienced growers become scarce~\citep{morcego2023}.
Growers therefore need a controller designed for one greenhouse to deliver the same gains when moved to another, without costly recalibration or retraining.
Recent surveys of the field list this need among the directions for future research~\citep{YU2025110603,agriculture15202135}.
We study this transfer problem in a simulated lettuce greenhouse.\footnote{\raggedright Code, configurations and seeds that reproduce the experiments are available at \url{https://github.com/gsoykan/context-conditioned-greenhouse-rl}.}

Two families of automatic controller, \gls{mpc} and \gls{rl}, dominate the research on greenhouse climate control.
\Gls{mpc} plans over a physical model of the greenhouse; where that model is uncertain, it plans against an assumed distribution of its parameters~\citep{BOERSMA2022177,svensen2024}.
\Gls{rl} learns a policy, a mapping from observations to actions, by training on simulated seasons.
Most studies of either family develop and evaluate a controller for a single greenhouse, with the greenhouse's parameters fixed (Table~\ref{tab:literature}).
Where \gls{rl} studies vary the physics at all, they treat the variation as parametric uncertainty and randomise all parameters, or all crop parameters, at once without supplying the sampled values to the policy~\citep{vanlaatum2025,vanlaatum2026,MSAAD2025449,liu2026kan}.
Moving a controller to another greenhouse can require recalibrating its model or retraining its policy~\citep{CHEN2026127437,MANSOUR2025101327}.

A physical greenhouse model describes the indoor climate through balances of heat, CO$_2$ and water vapour~\citep{vanhenten1994thesis}.
We call the constants in these balances that describe the greenhouse itself its physical coefficients.
They are analogous to masses and friction coefficients in models of robot dynamics~\citep{muratore2022}.
These coefficients are largely constant within a growing season but differ from one greenhouse to the next~\citep{VANTHOOR2011363,CHEN2026127437}.
The cover heat-transfer coefficient, for example, relates the rate of heat loss through the cover per unit of greenhouse floor area to the indoor--outdoor temperature difference.
The leakage coefficient sets the air exchange through gaps in the structure.
Differences between covers can be large: the measured heat-transfer coefficient of traditional single glass is two to three times that of the double glass tested by \citet{hemming2011coatings}.
A controller developed for one greenhouse therefore faces different dynamics when moved to another.
Planning with wrong coefficient values degrades control.
On the lettuce greenhouse model of \citet{vanhenten1994thesis}, an optimal controller reduced its constraint violations by a factor of five to thirty when the cover heat-transfer coefficient and the light-use efficiency of the crop were estimated online~\citep{XU201893}.

We refer to these coefficients as the \emph{context}.
Outside horticulture, a policy conditioned on its context earns a higher return inside the training range than one without it~\citep{kumar2021,Benjamins2023}, and a policy can often infer the context from a window of its own past observations~\citep{Yu2017PreparingFT,kumar2021}.
\citet{XU201893} also showed that a structural coefficient of a greenhouse can be identified from routine measurements.
The coefficient can therefore be supplied as its true value, inferred from past observations or estimated online.
However, supplying the context does not guarantee a higher return, because inputs that carry no information can lower the return of a policy that receives them~\citep{Beukman2023}.

To our knowledge, three questions remain open about conditioning a greenhouse policy on a physical coefficient.
First, no study has tested whether a policy conditioned on a physical coefficient of a greenhouse gains from it, because every greenhouse study that randomises the parameters for a learned policy supplies no parameter values to its policy (Table~\ref{tab:literature}).
The first question also covers whether any gain depends on how the coefficient varies: fixed within a season, as in a real greenhouse, or resampled at every control step, as three of the four such studies do.
Second, the coefficients that matter for control have been selected by sensitivity analysis under fixed control, as \citet{XU201893} did with the sensitivity table of \citet{vanhenten2003}, or by training a policy for each candidate~\citep{xie2021}.
The first can over-predict how much a coefficient matters, because feedback compensates part of a parameter error~\citep{XU201893}, and the second requires training a policy for every candidate.
A review of randomised simulation~\citep{muratore2022} recommends identifying the essential parameters first but offers no method.
Third, the three ways of supplying the coefficient to a policy have not been compared on a greenhouse: the true value, an inference from observations and an online estimate.

\begin{figure}[t]
  \centering
  \includegraphics[width=\columnwidth]{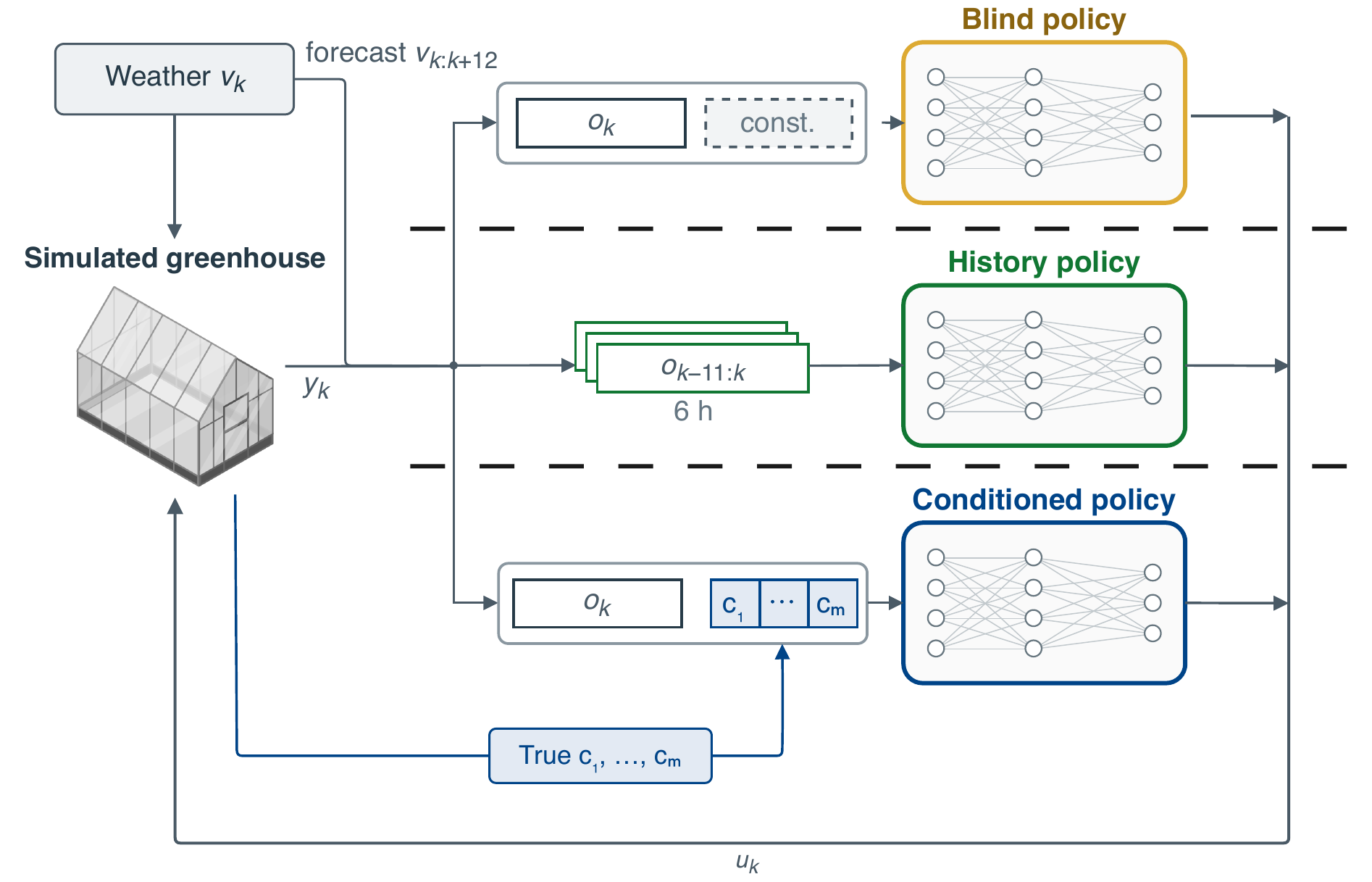}
  \caption{How information about the coefficient reaches each trained policy.
    The simulated greenhouse, the van Henten lettuce greenhouse model, turns the weather $v_k$ and the controls $u_k$ into the measured climate $y_k$.
    With the forecast $v_{k:k+12}$, the previous controls and the time, $y_k$ forms the observation $o_k$.
    The blind policy \policyb receives a constant padding entry in place of the coefficients, and the history policy \policyh its last twelve observations (6\,h).
    The conditioned policy \policyc receives the true values $c_1,\dots,c_m$ of the $m$ varied coefficients, one or two, drawn once per season or at every step.
    In each run, one policy controls the greenhouse.
    The estimated policy \policye, not drawn, is the trained \policyc evaluated with online estimates $\hat c_1,\dots,\hat c_m$ in place of the true values.}
  \label{fig:method}
\end{figure}

We address these gaps in simulations with the van Henten lettuce greenhouse model~\citep{vanhenten1994thesis}.
We ask for which physical coefficients a single \gls{rl} policy earns more return and profit when it is conditioned on them, and whether any such gain depends on how they vary.
We also ask how the value can be supplied in a greenhouse where it is not known: by inference from six hours of observations or by an online estimate.
Figure~\ref{fig:method} shows the three policies we train, which differ only in what they receive about the coefficient: no information, six hours of observations or its true value.
A fourth, the estimated policy, runs the conditioned policy with an online estimate in place of the true value.

Our central finding is that the gain from supplying a coefficient depends on which coefficient is supplied and on how it varies.
Our key contributions and findings are as follows.
\begin{enumerate}
  \item To our knowledge, the first greenhouse test of whether a policy conditioned on a physical coefficient gains from it, and of whether any such gain depends on how the coefficient varies.
    On weather years held out from training and selection, a policy with the cover heat-transfer coefficient in its input earned 0.47\,EUR\,m$^{-2}$ more profit per season than a policy without it, when the coefficient was fixed within the season.
    The gain came mostly from 8\,\% lower heating cost and partly from 1.4\,\% higher revenue.
    When the coefficient was resampled at every step, return rose but conditioning made no statistically significant difference to profit.
    Trained with per-step resampling, the policy showed no detectable profit gain even when the coefficient was then fixed.
  \item A pre-training screen that predicts whether conditioning on a coefficient will raise return.
    The screen classified all seven coefficients tested consistently with their observed return outcomes, with four used for calibration and three tested prospectively.
    Conditioning gave a detectable return gain only for the two coefficients with the highest screen values, the cover heat-transfer coefficient and the radiative heat load.
  \item A comparison of the three ways of supplying the coefficient: the true value, an inference from observations and an online estimate.
    An online estimate from twelve hours of routine measurements kept the policy's profit statistically equivalent to that with the true value.
    By contrast, a policy that received six hours of observations in place of the value earned less return than the policy without the coefficient, both inside the training range and above it.
\end{enumerate}

Section~\ref{sec:background} reviews domain randomisation and context-conditioned reinforcement learning, and greenhouse climate control under parametric uncertainty;
Section~\ref{sec:methods} presents the model and the control problem, defines the context and its regimes, and details the controllers, the pre-training screen, the online estimator and the experimental protocol;
Section~\ref{sec:results} reports the regime comparison, the comparison with inferred context, the screen evaluation, the identification of the coefficient, the comparison with \gls{mpc} and the two-coefficient experiment;
Section~\ref{sec:discussion} discusses the findings, Section~\ref{sec:limitations} states the limitations, and Section~\ref{sec:conclusion} concludes with the answers to the research questions and the next step.

\section{Background and related work}\label{sec:background}

\subsection{Domain randomisation and context-conditioned policies}\label{sec:bg_context}

A policy intended for several versions of one system is usually trained by domain randomisation, in which the simulator's parameters are drawn from a distribution during training and the policy maximises its expected return over that distribution~\citep{muratore2022}.
The policy observes the state but not the drawn parameters, so it is robust to the range yet blind to the instance.
Robustness has two costs.
One policy for many instances cannot exploit the specifics of any of them~\citep{Beukman2023}, and randomising more than the task needs produces a conservative policy with little gain in robustness~\citep{xie2021}.

In contextual reinforcement learning, the context is the set of parameters that defines each instance of a task: it is constant within an episode, differs between episodes, and changes the transition dynamics~\citep{Hallak2015ContextualMD}.
In the original formulation the policy does not observe it.
An optimal policy is only guaranteed to exist if it is conditioned on the context, and a policy that receives it fails less often than one that does not~\citep{Benjamins2023}.
The gain has been reported as reliable only for contexts within the range seen in training~\citep{GRAM}.
Far outside that range, a policy that adapts to an inferred context can fail more often than a robust policy~\citep{GRAM}.
The context must also be informative, because entries that carry no information can lower the return of a policy that receives them, increasingly as more such entries are added~\citep{Beukman2023}.

In robotics the context is privileged information, available in simulation but not on the robot, so a deployable policy infers it from a window of its own recent transitions~\citep{Yu2017PreparingFT,kumar2021}.
A theoretical analysis of domain randomisation supports this use of history, showing that a policy that acts on its past observations can approach the performance of the policy that is optimal for the true dynamics~\citep{Chen2022}.
A structural coefficient of a greenhouse, by contrast, is a physical quantity that routine measurements can identify, as the adaptive controller of \citet{XU201893} shows.

A further design choice is how often the parameters are resampled during training.
In robotics, they are usually drawn once per episode, which corresponds to fixing them within a season in our setting.
The review of randomised simulation calls this the most common approach, but one without a rigorous theoretical justification~\citep{muratore2022}.
One study compared drawing once per episode with resampling at every step, but for a disturbance rather than a parameter.
In quadruped locomotion, random forces injected at the robot's joints at every step produced a policy that reacts to brief perturbations, whereas a random offset on the joint actuation, held for the whole episode, let the policy adapt to a persistent change in the dynamics~\citep{campanaro2024}.
Neither of its policies received the sampled perturbation, so the comparison concerns robustness, not the value of context.
Whether the value of context depends on how the coefficient varies has therefore, to our knowledge, not been tested, in greenhouse control or beyond.
A recent position paper lists contexts that change on different time scales among the directions for future research~\citep{biedenkapp2026}.

\subsection{Greenhouse climate control under parametric uncertainty}\label{sec:bg_greenhouse}
\begin{table*}[!t]
  \centering
  \footnotesize
  \caption{Treatment of the physical parameters in RL and MPC studies on greenhouse models. Plant parameters: which vary in the main experiments, and how often. RL policy input: parameter values given to the policy. Model-based controller: parameter-matched plans with the plant's parameters, nominal with reference values, stochastic with a parameter distribution, estimated-parameter with online estimates and data-driven with a learned model. RL-tuned is an MPC tuned by RL. A dash means not applicable.}
  \label{tab:literature}
  \setlength{\tabcolsep}{7pt}
  \begin{tabular}{@{}lllll@{}}
    \toprule
    \textbf{Study} & \textbf{Plant model} & \textbf{Plant parameters} & \textbf{RL policy input} & \textbf{Model-based controller} \\
    \midrule
    \multicolumn{5}{@{}l}{\emph{No parametric uncertainty}} \\
    \addlinespace[2pt]
    \citet{morcego2023} & van Henten & fixed & none & parameter-matched \\
    \citet{YU2025101498} & study-specific & fixed & none & data-driven \\
    \citet{CHEN2026127437} & study-specific & fixed & none & -- \\
    \citet{XIAO2026111312} & van Henten & fixed & none & -- \\
    \citet{LU2026128621} & study-specific & fixed & none & parameter-matched \\
    \citet{JANG2026141404} & study-specific & fixed & none & -- \\
    \citet{ARNAUD2026111719} & van Henten & fixed & -- & data-driven \\
    \addlinespace[3pt]
    \multicolumn{5}{@{}l}{\emph{Uncertainty handled by the controller}} \\
    \addlinespace[2pt]
    \citet{BOERSMA2022177} & van Henten & fixed & -- & stochastic \\
    \citet{svensen2024} & van Henten & fixed & -- & stochastic \\
    \citet{KIM2025125841} & study-specific & fixed & -- & stochastic \\
    \citet{mallick2025} & van Henten & fixed & -- & RL-tuned \\
    \addlinespace[3pt]
    \multicolumn{5}{@{}l}{\emph{Randomised plant parameters}} \\
    \addlinespace[2pt]
    \citet{vanlaatum2025} & GreenLight & crop, per step & none & -- \\
    \citet{MSAAD2025449} & van Henten & all, per season & none & nominal \\
    \citet{vanlaatum2026} & van Henten & all, per step & none & nominal and stochastic \\
    \citet{liu2026kan} & van Henten & all, per step & none & -- \\
    \addlinespace[3pt]
    \multicolumn{5}{@{}l}{\emph{Parameter identification or adaptation to a greenhouse}} \\
    \addlinespace[2pt]
    \citet{XU201893} & van Henten & fixed & -- & estimated-parameter \\
    \citet{MANSOUR2025101327} & study-specific & fixed & none & nominal \\
    \citet{bie2026} & GreenLight & fixed & not reported & -- \\
    \bottomrule
  \end{tabular}
\end{table*}

Both controller families, \gls{mpc} and \gls{rl}, have been developed on several greenhouse models (Table~\ref{tab:literature}).
We use the van Henten lettuce greenhouse model, a common test case for both families.
\Gls{mpc} has been applied to that model since van Henten's own optimal-control studies~\citep{vanhenten1994thesis,vanhenten2003}, lately in robust and stochastic forms~\citep{BOERSMA2022177,svensen2024}.
One recent variant trains a neural network on the model's own simulations and lets it stand in for the physical model when the controller predicts ahead~\citep{ARNAUD2026111719}.
\Gls{rl} has been compared with \gls{mpc} on the model~\citep{morcego2023} and applied to it with safety constraints~\citep{liu2026kan} and with grower feedback~\citep{XIAO2026111312}.
\Gls{mpc} and \gls{rl} have also been combined on the same model.
A policy learned by \gls{rl} can supply the \gls{mpc} with the value of the states beyond its planning horizon and with the set of states a plan must end in~\citep{vanlaatum2026,MSAAD2025449}, or the \gls{mpc}'s own parameters can be learned from closed-loop data~\citep{mallick2025}.

Table~\ref{tab:literature} lists these and the other studies that use the van Henten model or address parametric uncertainty or transfer between greenhouses or climates, grouped by how they treat the physical parameters of the greenhouse.
For each study, it shows what an \gls{rl} policy receives about those parameters and what a model-based controller plans with.
Seven consider no parametric uncertainty and vary only the weather, the prices or the disturbances, with the parameters kept at one set of values.
Four handle the uncertainty in the controller.
The robust and stochastic \gls{mpc} studies~\citep{BOERSMA2022177,svensen2024,KIM2025125841} keep the plant at its nominal parameters and plan against a parameter distribution.
One of them adds a run with an offset plant~\citep{svensen2024}, and one learns a residual model online~\citep{KIM2025125841}.
\citet{mallick2025} learn the controller's own parametrisation against a single plant whose parameters the controller never observes.
Four randomise the parameters for a learned policy.
They perturb either all model parameters or all crop parameters at once with uniform relative noise, and none supplies the sampled values to the policy.
Three of the four resample the values at every control step~\citep{vanlaatum2025,vanlaatum2026,liu2026kan}, and one samples them once per season~\citep{MSAAD2025449}.
The remaining three identify the parameters or adapt the controller to a particular greenhouse.
One estimates two parameters online~\citep{XU201893}, one retrains its controller in a new greenhouse~\citep{MANSOUR2025101327}, and one calibrates the simulator offline to a single greenhouse without testing others~\citep{bie2026}.
Of the seven without parametric uncertainty, two state that a new greenhouse may require recalibrating the model and retraining~\citep{CHEN2026127437,ARNAUD2026111719}.
A third deployed its controller without retraining in three greenhouses in different regions, but all three had the same structure, so only the climate differed~\citep{YU2025101498}.

To our knowledge, on the van Henten model only the adaptive receding-horizon optimal controller of \citet{XU201893} receives an online estimate of a coefficient.
It re-estimated two coefficients every 24 hours from the indoor climate: the light-use efficiency and the cover heat-transfer coefficient, the main coefficient in our experiments.
The two coefficients were chosen by their uncertainty, by the sensitivity of the optimal-control performance to them~\citep{vanhenten2003} and by their identifiability from the measured climate.
With the estimate in the loop, constraint violations fell by a factor of five to thirty, while profit rose by less than one percent.
\citet{XU201893} gave feedback as one explanation for the small rise in profit.
A sensitivity analysis with the control held fixed had predicted a performance change of about ten percent for a 15\,\% error in the light-use efficiency, but under feedback the controller compensated most of that error before it reached the profit.

No study in Table~\ref{tab:literature} reports a learned policy conditioned on a physical coefficient, so it is open for which coefficients such conditioning raises return, whether the gain depends on how the coefficient varies, and how the value can be supplied in a greenhouse where it is not known.

\section{Methods}\label{sec:methods}

We tested in simulation for which physical coefficients of a greenhouse a policy gains from receiving their values, whether the gain depends on how a coefficient varies, and how the value can be supplied where it is not known.
The main experimental factor was what a policy received about these coefficients: no information, six hours of past observations, the true values or an online estimate.
Model-based controllers that plan with the nominal, the true, the estimated or a sampled set of values served as references.
All controllers were evaluated on return, profit and band penalty.
The six experiments in Table~\ref{tab:experiments} vary the regime of the coefficient, the range of its values, the coefficient itself and the number of coefficients.
\begin{table*}[t]
  \centering
  \footnotesize
  \setlength{\tabcolsep}{4pt}
  \caption{The six experiments, the question each answers and its main comparison, in the order of Sections~\ref{sec:res_regime}--\ref{sec:res_two}. Cover: the cover heat-transfer coefficient.}
  \label{tab:experiments}
  \begin{tabular}{@{}>{\raggedright\arraybackslash}p{3.2cm} >{\raggedright\arraybackslash}p{6.2cm} >{\raggedright\arraybackslash}p{5.3cm} >{\raggedright\arraybackslash}p{2.8cm}@{}}
    \toprule
    \textbf{Experiment} & \textbf{Question} & \textbf{Comparison} & \textbf{Coefficient} \\
    \midrule
    Regime & Does conditioning raise return and profit, and does the regime matter? & conditioned versus blind; per-season versus per-step regime & cover; radiative heat load separately \\
    \addlinespace
    Conditioned versus inferred context & Can six hours of observations replace the coefficient, also beyond the training range? & conditioned, history and blind; nominal, scenario and parameter-matched MPC & cover \\
    \addlinespace
    Screen evaluation & For which coefficients does conditioning raise return? & screen prediction versus realised conditioned-minus-blind gap & all seven \\
    \addlinespace
    Identification & Does an online estimate keep the gain that the true value gives? & estimated versus conditioned and blind; clean and noisy measurements & cover; radiative heat load separately \\
    \addlinespace
    Policy versus MPC with an estimate & Does a policy or a model-based controller make better use of an estimate? & estimated policy versus estimated-parameter MPC & cover \\
    \addlinespace
    Two coefficients & Do the gains of two coefficients add, and does a joint estimate keep them? & neither, one or both coefficients; true values versus joint estimates & cover and radiative heat load together \\
    \bottomrule
  \end{tabular}
\end{table*}

\subsection{The lettuce greenhouse model}\label{sec:model}

The plant, the system under control, is the van Henten lettuce greenhouse model~\citep{vanhenten1994thesis,vanhenten2003}, which couples the greenhouse climate with the growth of the crop.
Its four states are the crop dry weight $X_{\mathrm{d}}$ (\si{kg.m^{-2}}), the indoor CO$_2$ concentration $X_{\mathrm{c}}$ (\si{kg.m^{-3}}), the indoor air temperature $X_{\mathrm{T}}$ (\si{\celsius}) and the indoor vapour concentration $X_{\mathrm{h}}$ (\si{kg.m^{-3}}).
Three controls act on them: the CO$_2$ supply $U_{\mathrm{c}}$, the ventilation rate $U_{\mathrm{v}}$ and the heating power $U_{\mathrm{q}}$.
Four weather inputs act on them as well: the solar radiation $V_{\mathrm{rad}}$ and the outdoor CO$_2$ concentration $V_{\mathrm{c}}$, temperature $V_{\mathrm{T}}$ and vapour concentration $V_{\mathrm{h}}$.
Discretised with four fourth-order Runge--Kutta steps per control interval, the model is the state-space pair
\begin{equation}
  x_{k+1} = f(x_k, u_k, v_k; p), \qquad y_k = g(x_k), \label{eq:statespace}
\end{equation}
with $x \in \mathbb{R}^{4}$, $u \in \mathbb{R}^{3}$, $v \in \mathbb{R}^{4}$, $p \in \mathbb{R}^{23}$ the vector of physical coefficients, and $y$ the dry weight, the CO$_2$ concentration in ppm, the temperature and the relative humidity.
The model treats the greenhouse as a single compartment, with one well-mixed air volume for CO$_2$, heat and vapour, and one crop state.
Two terms of its energy balance contain the coefficients studied in most detail.
Heat is lost through the cover in proportion to the indoor--outdoor temperature difference, with the cover heat-transfer coefficient $c_{\mathrm{ai,ou}}$ as the constant of proportionality, and a fraction $c_{\mathrm{rad,q}}$ of the solar radiation heats the air.
These two coefficients, the leakage coefficient and four capacity coefficients are each a single entry of $p$, which lets them serve as context in the sense of Section~\ref{sec:context}.

We used the open-source environment \texttt{lettuce-greenhouse-gym}~\citep{lettucegym}, which implements the model used in related \gls{rl} studies, such as \citet{vanlaatum2026}, \citet{MSAAD2025449}, \citet{mallick2025} and \citet{morcego2023}.
A growing season lasts 40 days from day 39 of the year, with one control step every 30 minutes.
The season lies in late winter, when heating accounts for most of the operating cost.
The weather is the hourly record of KNMI station 344 at Rotterdam Airport, the Netherlands, interpolated to the 30-minute step.
The station does not measure CO$_2$, so outdoor CO$_2$ was fixed at 400\,ppm.
The controls range from zero to 1.2\,\si{mg.m^{-2}.s^{-1}} of CO$_2$, 7.5\,\si{mm.s^{-1}} of ventilation and 150\,\si{W.m^{-2}} of heating.
Each control may change by at most one tenth of its range per step, so the learned policies output increments to the previous controls.

The objective is van Henten's own economic criterion, with the prices of \citet{vanlaatum2026} and soft climate bands.
The reward for one step is
\begin{align}
  r_k ={}& c_{\mathrm{pri,2}}\,(X_{\mathrm{d},k+1} - X_{\mathrm{d},k}) - c_{\mathrm{q}}\, U_{\mathrm{q},k}\,\Delta t - c_{\mathrm{co2}}\, U_{\mathrm{c},k}\,\Delta t \nonumber\\
  & - \sum_{i} \bigl[ w_i^{-} (l_i - y_{i,k+1})_{+} + w_i^{+} (y_{i,k+1} - h_i)_{+} \bigr], \label{eq:reward}
\end{align}
where $(\cdot)_{+} = \max(0, \cdot)$, the sum runs over the CO$_2$, temperature and humidity observables, $(l_i, h_i)$ is the band of observable $i$ and $w_i^{\mp}$ its penalty weight below and above the band.
The heating term $U_{\mathrm{q},k}\,\Delta t$ is taken in kWh\,m$^{-2}$ and the CO$_2$ term $U_{\mathrm{c},k}\,\Delta t$ in kg\,m$^{-2}$, the units of the prices.
The bands are 500--1\,600\,ppm of CO$_2$, 10--20\,\si{\celsius} and relative humidity at most 80\,\%, soft limits that replace van Henten's hard constraints.
The reward treats the climate bands as soft constraints, as in soft-constrained \gls{mpc}~\citep{kerrigan2000soft}.
Each constraint violation is penalised by a weight times its magnitude, and the penalties are subtracted from the economic terms.
The penalty weights are those of \citet{vanlaatum2026}, who chose them to keep the penalty of a size comparable to the economic terms.
\citet{liu2026kan} use the same weights, and \citet{MSAAD2025449} use them with one weight for both sides of the temperature band.
The weights do not make a degree of temperature and a percentage point of humidity equally harmful to the crop.
The balances with their sub-expressions, the coefficient values, the prices and the penalty weights are given in \ref{app:model}.

The sum of the rewards over a season is the return.
The same sum without the penalty is the profit, an indicator of crop revenue minus heating and CO$_2$ costs.
Profit is in EUR\,m$^{-2}$ per season; return, whose penalty term carries no unit, is a plain number.
The penalty terms summed over a season give the band penalty, so return equals profit minus band penalty.
Return is the learning objective, the quantity every policy is trained to maximise.
Profit and band penalty are the application measures, which show what the grower earns and how far the climate leaves its bands.

The controller observes $y_k$, its previous controls and the time in the season.
It also observes the current weather and that of the next twelve steps (6\,h), as several \gls{rl} formulations do~\citep{vanlaatum2026,LU2026128621}.
We write $o_k$ for this observation, and $o_{k-11:k}$ for the last twelve of them.
The forecast is perfect for every controller, and forecast error is outside our scope.

\subsection{Context, regime and the coefficients studied}\label{sec:context}

\begin{figure}[t]
  \centering
  \includegraphics[width=\columnwidth]{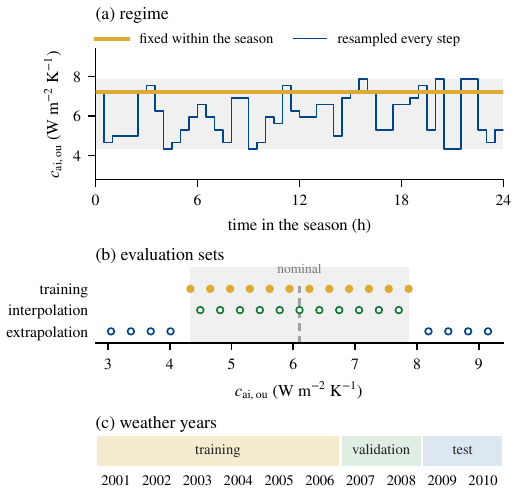}
  \caption{Sampling and evaluation protocol for the cover heat-transfer coefficient $c_{\mathrm{ai,ou}}$.
    (a) Example draws over the first 24\,h of a season.
    A value is sampled from the twelve training values once per season under the per-season regime and at every 30-min control step under the per-step regime.
    (b) Filled circles mark the training values.
    Open circles mark the eleven midpoints between consecutive training values for interpolation and the four values beyond each end of the training range for extrapolation.
    Grey shading in (a) and (b) marks the training range.
    The dashed line in (b) marks the nominal coefficient.
    (c) Measured weather years used for training, validation and testing.}
  \label{fig:protocol}
\end{figure}

The context is the set of physical coefficients of the model that differ between greenhouses and, in a real greenhouse, stay largely fixed within a growing season.
Time-varying crop quantities belong to the state.
How the coefficient varies during training and evaluation is its regime (Fig.~\ref{fig:protocol}a).
In the \emph{per-season} regime, a value is sampled once, when a season starts, and fixed within the season.
This regime matches a structural coefficient of a real greenhouse, which is largely constant within a season.
In the \emph{per-step} regime, the value is resampled at every control step, which has no physical counterpart.
This regime is included because three of the four greenhouse \gls{rl} studies that randomise their parameters do so at every step (Table~\ref{tab:literature}).

Of these coefficients, the cover heat-transfer coefficient $c_{\mathrm{ai,ou}}$ is the primary one, varied in every experiment.
The other six enter the screen and its evaluation: the radiative heat load $c_{\mathrm{rad,q}}$, the leakage coefficient $c_{\mathrm{leak}}$, and the CO$_2$, heat, vapour and ventilation-heat capacities $c_{\mathrm{cap,c}}$, $c_{\mathrm{cap,q}}$, $c_{\mathrm{cap,h}}$ and $c_{\mathrm{cap,q,v}}$.
The radiative heat load also enters the regime, identification and two-coefficient experiments.
These seven are all the greenhouse coefficients of the model, and the other sixteen are crop coefficients and physical constants (\ref{app:model}).
The cover coefficient aggregates conduction through the cover and convection on both of its sides.
It is a design property that differs between greenhouses with the type and insulation of the cover~\citep{VANTHOOR2011363}, for example between single and double glass~\citep{hemming2011coatings}.
It cannot be measured directly, but with the vents closed, indoor temperature relaxes towards outdoor temperature with time constant $c_{\mathrm{cap,q}}/c_{\mathrm{ai,ou}} \approx 1.4$\,h at the nominal values, so a few hours of temperature, heating and weather records suffice to estimate it.
\citet{XU201893} estimated the cover coefficient online for control on the same model.
The leakage coefficient is the designed contrast.
It also differs between greenhouses, but it acts on CO$_2$ with a time constant of about 150\,h at its nominal value.
A short window of data therefore cannot identify it, and any gain from conditioning on it could not be obtained online.
The remaining five coefficients test whether the screen predicts the absence of a gain as well as a gain.

Each coefficient is varied on a grid of 20 values between two multipliers of its nominal value, listed in \ref{app:model}.
The twelve central values, the middle 60\,\% of the grid, form the training range (Fig.~\ref{fig:protocol}b).
The four values at each end lie outside it and are used only in the extrapolation tests of the cover coefficient.
For the cover coefficient, the grid from 3.05 to 9.15\,\si{W.m^{-2}.K^{-1}} spans the measured range from double to single glass, although glazing values refer to the cover area and the model's coefficient to the floor area, so the comparison is approximate.
Each range is therefore expressed relative to the model's nominal value.
The leakage grid is logarithmic, so that halving and doubling the nominal value lie equally far from it.
The other grids are linear.

\subsection{Controllers}\label{sec:controllers}

The blind, conditioned and history policies map observations to control increments and are trained with soft actor--critic~\citep{haarnoja2018}, in the configuration of \citet{MSAAD2025449} and \citet{vanlaatum2026} (controller settings are given in \ref{app:config}).
The four policies are defined by what each receives about the coefficient (the three trained ones in Fig.~\ref{fig:method}); \policyc and its deployable form \policye are the designs under study, and \policyb and \policyh are their baselines:
\begin{itemize}
  \item \textbf{Blind policy} \policyb: receives no information about the coefficient, as in domain randomisation (Section~\ref{sec:bg_context}).
    Its input has the same entries as that of the conditioned policy, but the entry that holds the coefficient there is fixed, and observation normalisation reduces it to approximately zero.
This padding keeps the two networks equal in size, so a difference between them cannot come from the network.
  \item \textbf{Conditioned policy} \policyc: receives the value that governs the coming step, rescaled so that the training range maps onto $[0, 1]$.
    In the single-coefficient experiments every other coefficient keeps its nominal value in all seasons, so \policyc receives the true value of the only coefficient that varies.
  \item \textbf{History policy} \policyh: receives no coefficient but its last twelve observations, six hours, stacked into one vector.
    This window spans several thermal time constants of the greenhouse, so the coefficient could in principle be inferred from it.
    It represents the alternative to supplying the value, inferring the context from recent observations, as deployable policies in robotics do~\citep{Yu2017PreparingFT,kumar2021}.
    Its input is necessarily wider than that of the other two.
  \item \textbf{Estimated policy} \policye: the conditioned policy with unchanged weights that receives the online estimate of Section~\ref{sec:estimator} in place of the true value.
    This is the deployment case, in which the coefficient of the greenhouse is constant but not known and its value has to be estimated from the measurements of that season.
    Its reference is \policyc, which receives the true value.
\end{itemize}

Four model-based controllers, all \gls{mpc}, serve as references for the policies.
At every step, each solves a 12-step (6\,h) optimisation of the economic reward over the same numerical integration of the model that drives the simulation, with the climate bands as soft constraints at the reward's penalty weights.
Each applies the first control of the plan.
All four receive the plant's true state where the policies receive the observation, and all receive the same weather forecast.
They are therefore not competitors on equal terms.
The parameter-matched \gls{mpc}, which also plans with the true coefficient, is the best-informed reference.
The model of every \gls{mpc} needs a value for the coefficient, and the four differ in the value each plans with:
\begin{itemize}
  \item \textbf{Nominal MPC}: plans with the nominal value of the coefficient, listed in \ref{app:model}.
  \item \textbf{Parameter-matched MPC}: plans with the true coefficient.
  \item \textbf{Estimated-parameter MPC}: plans with the online estimate.
  \item \textbf{Scenario MPC}: draws five coefficient values from the training values before each solve and optimises one control sequence against their mean reward, a simple form of the sample-based \gls{mpc} of \citet{BOERSMA2022177} and \citet{vanlaatum2026}.
\end{itemize}

Between \policyb, \policyc and \policyh, only the observation differs.
The training distribution, the algorithm, the budget and the rule by which the reported policy is chosen are identical, so a gap between them is attributed to what each receives about the coefficient.
The policy \policye is a learned policy and the estimated-parameter \gls{mpc} a model-based controller.
The \gls{mpc} also receives the true state and takes up a new estimate at most every 24 steps, whereas \policye takes up each one at once.
Both run the same estimator on the measurements of their own season (\ref{app:estimator}).

\subsection{Pre-training screen}\label{sec:screen}

Before any policy was trained, four screens, in the sense of sensitivity analysis~\citep{morris1991}, were computed for each of the seven coefficients to predict for which coefficients conditioning raises return.
The screening rule applies a threshold to the controller-mismatch loss.
The profit sensitivity, the control shift and the decision regret are alternative screens for comparison.
All four use the same perturbed values of the coefficient and the same ten-day weather window.
\ref{app:screens} defines all four screens and the representative states at which the control shift and the decision regret are evaluated.

The controller-mismatch loss is the return a model-based controller loses by planning with the nominal value of the coefficient instead of the true one.
Let $\bar c$ be the nominal value of the coefficient and $c_{\pm} = (1 \pm \delta)\,\bar c$ its perturbed values, with $\delta = 0.2$.
Let $R_{c}(\kappa)$ be the ten-day return of a controller $\kappa$ on the plant whose coefficient is $c$, and $\kappa_{c}$ the \gls{mpc} that plans with coefficient $c$.
Thus $\kappa_{\bar c}$ is the nominal and $\kappa_{c}$ the parameter-matched \gls{mpc}.
Both plan over a 3\,h horizon instead of the 6\,h of the reference \gls{mpc}, to limit computational cost.
The loss, averaged over the two perturbed plants, is
\begin{equation}
  S_{\mathrm{c}} = \frac{1}{2}\sum_{c \in \{c_-, c_+\}} \bigl[ R_{c}(\kappa_{c}) - R_{c}(\kappa_{\bar c}) \bigr]. \label{eq:screen_c}
\end{equation}
This is the comparison used to assess adaptive and robust controllers on the same model~\citep{XU201893,mallick2025}.
It is the only one of the four that is itself a closed-loop comparison of controllers, as the experiments are.

The three alternatives ask how much the plant changes, how much the controller's action changes and how much return one decision loses when the coefficient is wrong.
The \emph{profit sensitivity} $S_{\mathrm{a}}$ is the relative change in ten-day profit per relative change in the coefficient under a fixed control, a finite-difference form of the sensitivity of \citet{vanhenten2003} with a mid-range control in place of the optimal one.
\citet{XU201893} found that a parameter error changed closed-loop profit much less than open-loop profit, so the profit sensitivity is included as the open-loop baseline for the controller-mismatch loss.
The \emph{control shift} $S_{\mathrm{b}}$ is how far the first control of the parameter-matched \gls{mpc} moves between the two perturbed plants.
It follows the contextual-\gls{rl} result that context has value only where the optimal action differs between contexts~\citep{Benjamins2023}.
The \emph{decision regret} $S_{\mathrm{d}}$ is the return lost by applying the constant control that was best under the nominal coefficient instead of the one best under the true coefficient.
It is the value of clairvoyance of decision analysis~\citep{howard1966}, applied to one control decision.

Under the rule, conditioning on a coefficient is predicted to raise return if $S_{\mathrm{c}} \ge 0.05$ return per ten days.
The threshold was calibrated on the return gap \policyc $-$ \policyb of four coefficients on the validation years.
The rule was then fixed and applied to the remaining three coefficients before their policies were trained.
Before their policies were trained, the radiative heat load and the CO$_2$ capacity were also chosen as a test pair, because the controller-mismatch loss and the decision regret ranked them in opposite order.

\subsection{Online identification of the coefficient}\label{sec:estimator}

The estimator recovers a coefficient from routine measurements by fitting the model's own one-step prediction to the measured states.
Let $F(x, u, v; c)$ be the model's one-step map, the state the integrator predicts for the next step from the state $x$, the controls $u$ and the weather $v$ under coefficient $c$.
Let $\mathcal{I}$ be the state equations the coefficient enters, the temperature balance for the cover coefficient and for the radiative heat load.
Over a window of the last $W$ transitions, the estimate at step $t$ is
\begin{equation}
  \hat c_t = \arg\min_{c} \sum_{k=t-W}^{t-1} \sum_{i \in \mathcal{I}} \omega_i^{2} \bigl[ F_i(x_k, u_k, v_k; c) - x_{k+1,i} \bigr]^{2}, \label{eq:estimator}
\end{equation}
where the weight $\omega_i = 1/\operatorname{sd}(\Delta x_i)$ is the inverse standard deviation of the observed one-step changes of state $i$ over the window, so that equations of different units count equally.
The minimisation is by Gauss--Newton iteration with the exact derivative of the integrator, and a standard error of $\hat c_t$ follows from the residuals.
The measurements entering (\ref{eq:estimator}) are those a climate computer records in any greenhouse: indoor and outdoor temperature, heating, ventilation and radiation.
No crop state is used.
We chose a physical estimator over a learned one because it returns a value in physical units with an error bar and needs no training data.
It is also not bounded to the training range, so it identifies a value beyond the range as readily as one inside it.
The measurements come from the same model equations that the estimator fits, so the fit is exact up to sensor noise.
\ref{app:estimator} presents the derivation, the solver settings, the standard error, the extension of the fit to two coefficients at once, and the known bias of fitting one-step predictions to measured states.

The estimate is produced causally and replaces the true value at the input of the controller that uses it, \policye or the estimated-parameter \gls{mpc}, while the plant keeps the true value.
Until the window has filled, the controller receives the nominal value, and from then on the fit is repeated after every step.
The cover coefficient multiplies the indoor--outdoor temperature difference, which is present at every hour, and its window is 12\,h (24 transitions).
The radiative heat load multiplies solar radiation, so its window is 24\,h (48 transitions), a full day, which always contains daylight, and a 12\,h window is kept for it as a negative control.
Identification is evaluated with clean signals and with Gaussian noise of 0.1\,\si{\celsius} on the indoor temperature measurement, the condition at deployment.
The noise enters only the estimator's measurements, not the controllers' observations.

\subsection{Training and evaluation protocol}\label{sec:protocol}

Training, checkpoint selection and testing used disjoint measured weather years from one station (Fig.~\ref{fig:protocol}c).
The years 2001 to 2006 were used for training, with one year drawn at random for each training season.
The years 2007 and 2008 were used for validation, that is, for checkpoint selection and for developing the experiments.
The years 2009 and 2010 were reserved for testing, and each experiment was evaluated on them only after it had been fixed.
Two decisions came after the first evaluation on the test years.
The equivalence margin was applied as an absolute value to both weather sets (Section~\ref{sec:statistics}), and, as a follow-up to the regime results, the policies of the regime experiment were also evaluated across regimes (Section~\ref{sec:experiments}).

Training drew the coefficient uniformly from the twelve values of the training range, once per season under the per-season regime and at every control step under the per-step regime.
Evaluation used four sets of values.
The first is the twelve training values, the in-distribution set.
The second is eleven unseen values interior to the training range, the midpoints between consecutive training values, which test interpolation.
The other two are the four values below and the four above the range, which test extrapolation and are reported separately as the lower and upper tail.
The terms follow the taxonomy of generalisation in reinforcement learning of \citet{kirk2023zsg}, in which a test context within the range of the training contexts interpolates and one outside it extrapolates.
All results on the test years therefore measure generalisation rather than training performance alone.
Every set tests unseen weather from the same station, and the interpolation and extrapolation sets also test coefficient values on which no policy was trained.

\begin{figure}[t]
  \centering
  \includegraphics[width=\linewidth]{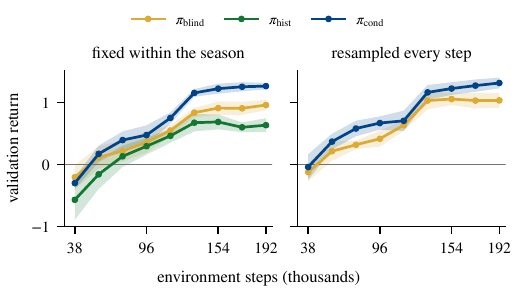}
  \caption{Validation-year return used for checkpoint selection, for the copies saved every 19\,200 steps during training. Left: policies trained with the cover heat-transfer coefficient fixed within the season. Right: policies trained with it resampled at every control step. Lines: mean over the ten training seeds of each policy, shaded with its 95\,\% confidence interval.}
  \label{fig:learning_curves}
\end{figure}

Every policy was trained for 192\,000 environment steps, the budget of the adopted configuration.
A pilot of five training runs per policy fixed the protocol, including the budget, and the main runs used ten fresh training seeds.
Copies of the policy were saved every 19\,200 steps, and the reported policy is the copy with the highest mean return on the validation years at training values only.
For the policies trained on the cover coefficient, the mean validation return rose from each copy to the next up to the copy at 134\,400 steps, and no reported copy was saved earlier (Fig.~\ref{fig:learning_curves}).

Within each reported comparison, all policies were evaluated on the same weather years.
They were evaluated at the same coefficient values or, under the per-step regime, on the same twelve seeded sequences of draws per year.

\subsection{Experimental comparisons}\label{sec:experiments}

The first five experiments are specified as follows:
\begin{itemize}
  \item \textbf{Regime}: \policyb and \policyc were trained under each regime.
    The value of context is the conditioned-minus-blind gap within a regime, and the regime effect is the difference between the two gaps.
    The experiment was repeated on the radiative heat load, to check that the effect is not particular to the cover coefficient.
    To separate the regime of training from that of evaluation, the policies trained on the cover coefficient with per-step resampling were also evaluated with the coefficient fixed within the season, the condition in a greenhouse, at its twelve training values and without retraining.
  \item \textbf{Conditioned versus inferred context}: \policyc, \policyh and \policyb{}, trained under the per-season regime, were compared pairwise on each of the four sets of values, with the nominal, scenario and parameter-matched \gls{mpc} as references.
    The two tails are reported separately, because a cover that loses more heat than any training value poses a different problem from one that loses less.
  \item \textbf{Screen evaluation}: \policyb and \policyc were trained for each of the seven coefficients.
    The criterion is the number of coefficients whose realised gap the screening rule classifies correctly.
  \item \textbf{Identification}: the trained \policyc of each seed was reused, with the estimate in place of the true value in its input.
    The criterion is that \policye and \policyc differ in profit by less than the equivalence margin, so that profit stays at the level the true value gives.
  \item \textbf{Policy versus MPC with an estimate}: each controller that uses an estimate is judged against its own true-value counterpart, \policye against \policyc and the estimated-parameter \gls{mpc} against the parameter-matched \gls{mpc}.
    The criterion is the fraction of the gain from the true value that each retains, and the two are then compared on the return they reach with their estimates.
\end{itemize}

In the \emph{two-coefficient} experiment, each season drew the cover coefficient and the radiative heat load independently from their training ranges.
Four policies of equal input width were trained: \policyb and three conditioned policies, \policycover, \policyrad and \policyboth, which observe the cover coefficient, the radiative heat load or both.
The observation carries one slot per coefficient, which holds the rescaled true value or a constant.
The four policies were evaluated on a $6 \times 6$ grid of coefficient pairs, which combines every second training value of the cover coefficient with every second one of the radiative heat load.
\policyboth was then evaluated on the same grid without retraining, with the joint estimate in place of the two true values in its input.
The hypotheses of this experiment were sized on the test-year effects of the single-coefficient experiments and fixed before training.
They were that the value of context is additive, that is, the gain from receiving both coefficients equals the sum of the two single-coefficient gains, and that the gain from each coefficient remains when the other varies without being observed.
The further hypotheses were that the joint estimate at 24\,h retains the gain of \policyboth, and that the 12\,h window does not.

\subsection{Statistical analysis}\label{sec:statistics}

The unit of analysis is the training run, one policy trained from one random seed.
Ten such runs per policy give ten paired replicates of every comparison between learned policies.
For each run, the metric of interest is first averaged over its evaluation seasons, every coefficient value of a set, or under the per-step regime every sequence of draws, in every evaluation year.
The differences between policies are then taken per run, so that the two policies compared always share the same training seed and the same evaluation seasons.
The ten paired differences are summarised by their mean and a 95\,\% confidence interval from the $t$-distribution, reported as the mean $\pm$ the half-width of the interval.
The regime effect is the difference between two such paired gaps, and the interaction of the two-coefficient experiment is one gap minus the sum of two; both are taken per run before the interval.
The intervals quantify the uncertainty in the mean paired difference across training seeds, conditional on the evaluation years and coefficient values.
The variation across coefficient values is shown per value in Fig.~\ref{fig:e2_profile} and per set of values in Tables~\ref{tab:e2_gaps}--\ref{tab:e6_routes}.
The model-based controllers have no training seed, so any comparison involving them is a difference of means over seasons, without an interval.

Results on the climate bands are reported descriptively, as paired differences in the band penalty with their intervals and without an equivalence margin.
Per band, \ref{app:bands} reports the hours outside the band and the mean and maximum violation, the amount by which an observable lies outside its band, each in the band's own unit.
Identification error is the mean relative error of the estimate over the last 20 days of the 40-day season, once the estimate has settled.
Decision latency is defined in \ref{app:estimator}.

Equivalence in profit is judged against an absolute margin of 0.106\,EUR\,m$^{-2}$ per season.
The margin rule, 5\,\% of the mean seasonal profit of \policyb on the validation years, was fixed after the pilot and before the main runs, and 0.106\,EUR\,m$^{-2}$ is its value for the main runs.
Applying this value as an absolute margin to both weather sets was decided after the first evaluation on the test years, because the profit of \policyb there is close to zero (\num{0.05}\,EUR\,m$^{-2}$ per season) and a margin relative to it would be nearly zero.
A profit difference is reported as equivalent when its whole 95\,\% interval lies within the margin, whatever its sign, and as a gain when its interval lies entirely above zero and its mean exceeds the margin.
Any other difference in profit or return is reported as not statistically significant when its interval contains zero and as a reduction when its interval lies entirely below zero.
Return carries no margin, so a return difference is reported as a gain when its interval lies entirely above zero and is never reported as equivalent.

\section{Results}\label{sec:results}

\subsection{Regime of the coefficient}\label{sec:res_regime}
\begin{figure}[t]
  \centering
  \includegraphics[width=\linewidth]{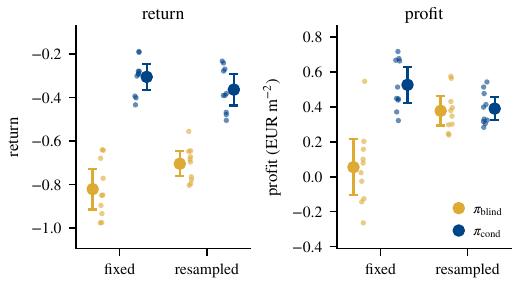}
  \caption{Return and profit per season of \policyb and \policyc when the cover heat-transfer coefficient, drawn from its in-distribution values, is fixed within the season or resampled at every control step. Dots are the training seeds; the marker is their mean with its 95\,\% confidence interval.}
  \label{fig:e1_regime}
\end{figure}

The profit difference from conditioning depended on the regime (Fig.~\ref{fig:e1_regime}).
With the coefficient fixed within the season, \policyc earned \num{0.516} $\pm$ \num{0.138} more return and \num{0.472} $\pm$ \num{0.182} more profit than \policyb, a seasonal profit of \num{0.526} against \num{0.054}\,EUR\,m$^{-2}$.
With per-step resampling, the return gain was a third smaller, \num{0.341} $\pm$ \num{0.084}, and the profit difference, \num{0.013} $\pm$ \num{0.103}, was not significant.
The regime effect, the per-season minus the per-step difference, was \num{0.459} $\pm$ \num{0.212} for profit and not significant for return.

\begin{figure*}[t]
  \centering
  \includegraphics[width=\textwidth]{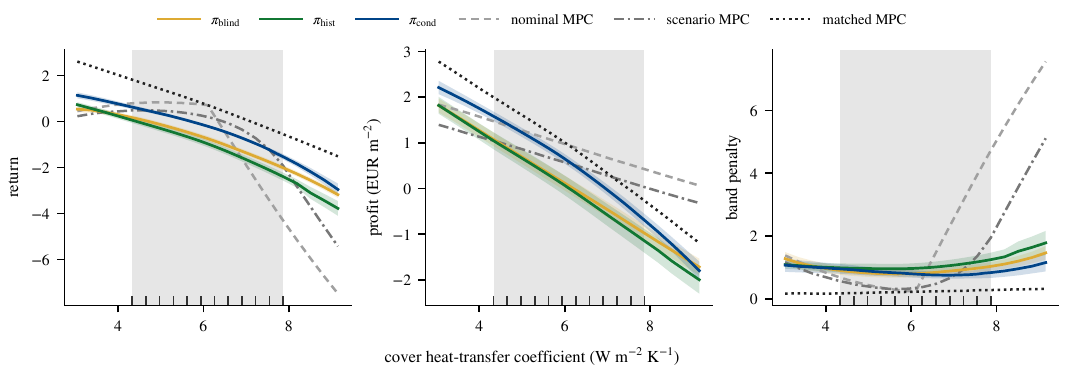}
  \caption{Return, profit and band penalty per season against the cover heat-transfer coefficient. Solid lines: learned policies, mean over the ten training seeds, shaded with its 95\,\% confidence interval. Broken lines: model-based controllers, mean over the two evaluation years, with ``matched'' for the parameter-matched MPC. The ticks mark the twelve training values and the grey background their range. All other values were not seen in training, the midpoints between ticks for interpolation and the values below and above the range for extrapolation.}
  \label{fig:e2_profile}
\end{figure*}

Most of the per-season profit gain came from heating.
Compared with \policyb, \policyc spent \num{8.3}\,\% less on heating, \num{0.431} $\pm$ \num{0.111}\,EUR\,m$^{-2}$, and earned \num{1.4}\,\% more revenue, \num{0.080} $\pm$ \num{0.047}.
A CO$_2$ cost higher by \num{0.04}, which was not significant, offset part of this.
The difference in band penalty contained zero, although \policyc spent \num{87} $\pm$ \num{34} more hours outside the temperature band (\ref{app:bands}).
Almost all of them were below the lower limit of 10\,\si{\celsius}, where \policyc lay on average \num{0.15}\,\si{\celsius} under it, against \num{0.32}\,\si{\celsius} for \policyb.
Under per-step resampling, the return gain came almost entirely from a band penalty smaller by \num{0.328} $\pm$ \num{0.098}, and the differences in heating cost and revenue contained zero.

With the coefficient fixed within the season in testing, the profit gain from conditioning was larger after training under the per-season regime than under the per-step regime, by \num{0.462} $\pm$ \num{0.210}.
Trained under the per-step regime, \policyc still earned \num{0.411} $\pm$ \num{0.081} more return than \policyb, but its profit difference, \num{0.010} $\pm$ \num{0.103}, was not significant, and no heating-cost reduction was detected.
Trained under the per-season regime, \policyc earned \num{0.132} $\pm$ \num{0.100}\,EUR\,m$^{-2}$ more profit than \policyc trained under the per-step regime, mainly through \num{0.117} $\pm$ \num{0.077} lower heating cost, at a return that did not differ significantly.
The training regime also changed \policyb, which, trained under the per-step regime, heated less and accepted more band penalty, with a profit higher by \num{0.329} $\pm$ \num{0.210} and a return that did not differ significantly.
Against this \policyb, trained as in three of the four randomising greenhouse studies (Table~\ref{tab:literature}), \policyc trained under the per-season regime earned \num{0.468} $\pm$ \num{0.088} more return and \num{0.142} $\pm$ \num{0.128}\,EUR\,m$^{-2}$ more profit, with a band penalty lower by \num{0.326} $\pm$ \num{0.171}.

With the radiative heat load fixed within the season, \policyc earned \num{0.123} $\pm$ \num{0.078} more return and \num{0.142} $\pm$ \num{0.080} more profit than \policyb, about a quarter of the return gain for the cover coefficient.
Under per-step resampling, neither the return difference, \num{0.132} $\pm$ \num{0.286}, nor the profit difference, \num{0.034} $\pm$ \num{0.248}, was significant.
Both gains were therefore detected only with the coefficient fixed within the season, although the mean return difference per step was as large as per season.
Neither regime effect was significant, so the experiment could not confirm that the regime mattered for this coefficient.

\subsection{Conditioned versus inferred context}\label{sec:res_history}
\begin{table}[t]
  \centering
  \footnotesize
  \caption{Paired differences between the three policies at the four sets of values of the cover heat-transfer coefficient: in-distribution (the twelve values the policies were trained on), interpolation, and extrapolation below and above the range. Mean $\pm$ half-width of the 95\,\% confidence interval; profit in EUR\,m$^{-2}$ per season.}
  \label{tab:e2_gaps}
  \setlength{\tabcolsep}{4pt}
  \begin{tabular}{@{}lrrr@{}}
    \toprule
    & \textbf{\policyc $-$ \policyb} & \textbf{\policyc $-$ \policyh} & \textbf{\policyh $-$ \policyb} \\
    \midrule
    \multicolumn{4}{@{}l}{\emph{in-distribution}} \\
    \quad return & \num{0.516} $\pm$ \num{0.138} & \num{0.754} $\pm$ \num{0.160} & \num{-0.237} $\pm$ \num{0.185} \\
    \quad profit & \num{0.472} $\pm$ \num{0.182} & \num{0.548} $\pm$ \num{0.192} & \num{-0.076} $\pm$ \num{0.223} \\
    \addlinespace[2pt]
    \multicolumn{4}{@{}l}{\emph{interpolation}} \\
    \quad return & \num{0.520} $\pm$ \num{0.137} & \num{0.757} $\pm$ \num{0.158} & \num{-0.237} $\pm$ \num{0.186} \\
    \quad profit & \num{0.479} $\pm$ \num{0.182} & \num{0.553} $\pm$ \num{0.192} & \num{-0.074} $\pm$ \num{0.223} \\
    \addlinespace[2pt]
    \multicolumn{4}{@{}l}{\emph{extrapolation below}} \\
    \quad return & \num{0.521} $\pm$ \num{0.202} & \num{0.471} $\pm$ \num{0.187} & \num{0.050} $\pm$ \num{0.111} \\
    \quad profit & \num{0.439} $\pm$ \num{0.187} & \num{0.453} $\pm$ \num{0.165} & \num{-0.013} $\pm$ \num{0.226} \\
    \addlinespace[2pt]
    \multicolumn{4}{@{}l}{\emph{extrapolation above}} \\
    \quad return & \num{0.336} $\pm$ \num{0.208} & \num{0.873} $\pm$ \num{0.317} & \num{-0.536} $\pm$ \num{0.244} \\
    \quad profit & \num{0.075} $\pm$ \num{0.227} & \num{0.316} $\pm$ \num{0.242} & \num{-0.240} $\pm$ \num{0.260} \\
    \bottomrule
  \end{tabular}
\end{table}

The return of \policyc stayed above that of \policyh and \policyb at every value of the cover coefficient, while all three policies earned less as the cover lost insulation (Fig.~\ref{fig:e2_profile}).
For the history policy, six hours of observations did not replace the value.
In distribution, \policyc earned \num{0.548} $\pm$ \num{0.192}\,EUR\,m$^{-2}$ more profit than \policyh (Table~\ref{tab:e2_gaps}).
The history policy fell below \policyb in return, inside the training range and, twice as far, above it.
The gain of \policyc over \policyb carried over to unseen values.
In interpolation it was within \num{0.01} of that in distribution, and below and above the range \policyc kept a gain in return, although above the range its profit difference was not significant.

Among the model-based references, the parameter-matched \gls{mpc} stayed above every learned policy over the whole grid.
The nominal \gls{mpc}, which plans with the nominal value, earned more than \policyc for true values from about 4.3 to 6.4\,\si{W.m^{-2}.K^{-1}}, around and below that value, and less elsewhere.
Above the range it collapsed, to \num{-6.33} per season with about 21 times the band penalty of the parameter-matched \gls{mpc}.
The scenario \gls{mpc}, which plans against a distribution of values, earned more than \policyc in distribution but less in both directions of extrapolation.

\subsection{Screen evaluation}\label{sec:res_screen}
\begin{figure}[t]
  \centering
  \includegraphics[width=\linewidth]{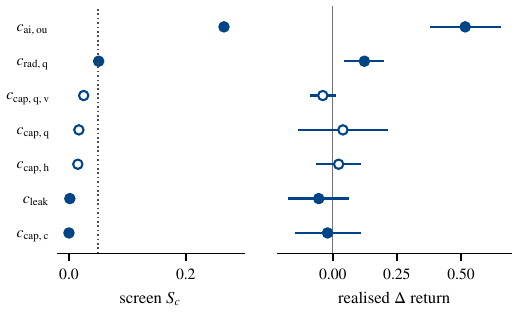}
  \caption{Screen evaluation for the seven coefficients, one per row. Left: the controller-mismatch loss $S_c$, in return per ten days, with the rule's threshold as the dotted line. Right: the realised return gap \policyc $-$ \policyb per season, mean with its 95\,\% confidence interval. Filled markers are the four coefficients the rule was set on, open markers the three predicted before their policies were trained.}
  \label{fig:e4_screen}
\end{figure}

The controller-mismatch loss ranked the two coefficients with a detectable return gain, the cover heat-transfer coefficient and the radiative heat load, above the other five (Fig.~\ref{fig:e4_screen}).
With its threshold set on four of the coefficients, the rule classified all seven consistently with their return outcomes.
Its predictions for the other three, the heat, ventilation-heat and vapour capacities, were made before their policies were trained, and none of the three showed a detectable gain, as predicted.
Because both coefficients with a gain were among the four that set the threshold, this prospective test checked only that the screen did not mark coefficients without a gain.
Any threshold between the largest screen value without a detectable gain and the smallest with one gives the same classifications.
This interval spans a factor of two, but the chosen \num{0.05} lies \num{1.6}\,\% below its upper end.

The alternative screens separated the two groups less well (\ref{app:screens}).
The control shift correlated slightly more closely with the realised gap, \num{0.79} against \num{0.71} in rank correlation.
No threshold on it, on the decision regret or on the signed profit sensitivity separated the groups, however.
The magnitude of the profit sensitivity did separate the groups, but only for thresholds in a window 2\,\% wide.
In the pair chosen in advance, the controller-mismatch loss ranked the radiative heat load above the CO$_2$ capacity, as the outcome did, whereas the control shift and the decision regret did not.

\subsection{Identification}\label{sec:res_identification}
\begin{table}[t]
  \centering
  \footnotesize
  \caption{The policy \policye: mean relative error of the online estimate over the last 20 days of each 40-day season and the paired return differences to \policyb and \policyc (mean $\pm$ half-width of the 95\,\% confidence interval), with sensor noise of 0.1\,\si{\celsius} on the indoor temperature. In-distribution: the twelve values the policies were trained on.}
  \label{tab:e5_identification}
  \setlength{\tabcolsep}{4pt}
  \begin{tabular}{@{}lrrr@{}}
    \toprule
    & \textbf{Error (\%)} & \textbf{\policye $-$ \policyb} & \textbf{\policye $-$ \policyc} \\
    \midrule
    \multicolumn{4}{@{}l}{\emph{$c_{\mathrm{ai,ou}}$, 12\,h window}} \\
    \hspace{0.6em}in-distribution & \num{0.5} & \num{0.512} $\pm$ \num{0.138} & \num{-0.004} $\pm$ \num{0.001} \\
    \hspace{0.6em}interpolation & \num{0.5} & \num{0.517} $\pm$ \num{0.137} & \num{-0.003} $\pm$ \num{0.001} \\
    \hspace{0.6em}extrapolation below & \num{0.6} & \num{0.516} $\pm$ \num{0.199} & \num{-0.005} $\pm$ \num{0.005} \\
    \hspace{0.6em}extrapolation above & \num{0.5} & \num{0.300} $\pm$ \num{0.197} & \num{-0.036} $\pm$ \num{0.015} \\
    \addlinespace[2pt]
    \multicolumn{4}{@{}l}{\emph{$c_{\mathrm{ai,ou}}$, 6\,h window}} \\
    \hspace{0.6em}in-distribution & \num{1.0} & \num{0.512} $\pm$ \num{0.139} & \num{-0.004} $\pm$ \num{0.001} \\
    \hspace{0.6em}interpolation & \num{1.0} & \num{0.517} $\pm$ \num{0.138} & \num{-0.003} $\pm$ \num{0.001} \\
    \hspace{0.6em}extrapolation below & \num{1.3} & \num{0.521} $\pm$ \num{0.199} & \num{-0.000} $\pm$ \num{0.004} \\
    \hspace{0.6em}extrapolation above & \num{0.9} & \num{0.320} $\pm$ \num{0.196} & \num{-0.016} $\pm$ \num{0.017} \\
    \addlinespace[2pt]
    \multicolumn{4}{@{}l}{\emph{$c_{\mathrm{rad,q}}$, in-distribution}} \\
    \hspace{0.6em}12\,h window & \num{19.8} & \num{-0.609} $\pm$ \num{0.320} & \num{-0.733} $\pm$ \num{0.280} \\
    \hspace{0.6em}24\,h window & \num{0.6} & \num{0.123} $\pm$ \num{0.078} & \num{0.000} $\pm$ \num{0.001} \\
    \bottomrule
  \end{tabular}
\end{table}

With an online estimate from 12\,h of noisy measurements, the profit of \policye was equivalent to that of \policyc on every set of values of the cover coefficient.
The estimate settled within \num{0.5} to \num{0.6}\,\% of the true value (Table~\ref{tab:e5_identification}).
The mean profit differences were at most \num{0.013}\,EUR\,m$^{-2}$ per season, against an equivalence margin of \num{0.106}\,EUR\,m$^{-2}$.
The largest mean reduction in return, \num{0.036} $\pm$ \num{0.015} above the range, came with \num{0.050} $\pm$ \num{0.014} more band penalty.
To approximate the observation history of \policyh, the estimator was also run with a 6\,h window.
It identified the coefficient within \num{0.9} to \num{1.3}\,\%, and the mean return of \policye was at most \num{0.016} below that of \policyc.

The radiative heat load needed a longer window.
With the 12\,h window, its estimate was \num{19.8}\,\% off under noise, and \policye fell \num{0.609} $\pm$ \num{0.320} below \policyb in return, five times the gain that the true value gave.
With a 24\,h window, which always contains daylight, the error dropped to \num{0.6}\,\%, and \policye kept its gain over \policyb, with mean return within \num{0.001} of that of \policyc and equivalent profit.
Without noise, every window gave the exact value.

\subsection{Policy versus MPC with an estimate}\label{sec:res_routes}
\begin{table}[t]
  \centering
  \footnotesize
  \caption{Learned policies and model-based controllers that use no value of the coefficient or its nominal value, its online estimate, or its true value, at the in-distribution values of the cover heat-transfer coefficient and in extrapolation below and above its range. In-distribution: the twelve values the policies were trained on. Mean return and mean band penalty per season. \policye and the estimated-parameter MPC use the noisy estimate.}
  \label{tab:e6_routes}
  \setlength{\tabcolsep}{1.2pt}
  \begin{tabular}{@{}lrrrrrr@{}}
    \toprule
    & \multicolumn{3}{c}{\textbf{Return}} & \multicolumn{3}{c}{\textbf{Penalty}} \\
    \cmidrule(lr){2-4}\cmidrule(lr){5-7}
    & in-dist. & below & above & in-dist. & below & above \\
    \midrule
    \multicolumn{7}{@{}l}{\emph{learned policies}} \\
    \hspace{0.6em}\policyb & \num{-0.822} & \num{0.430} & \num{-2.719} & \num{0.876} & \num{1.111} & \num{1.276} \\
    \hspace{0.6em}\policye & \num{-0.310} & \num{0.945} & \num{-2.419} & \num{0.835} & \num{1.026} & \num{1.065} \\
    \hspace{0.6em}\policyc & \num{-0.306} & \num{0.951} & \num{-2.383} & \num{0.832} & \num{1.029} & \num{1.015} \\
    \addlinespace[2pt]
    \multicolumn{7}{@{}l}{\emph{model-based controllers}} \\
    \hspace{0.6em}nominal & \num{-0.629} & \num{0.601} & \num{-6.330} & \num{1.572} & \num{1.102} & \num{6.527} \\
    \hspace{0.6em}estimated-parameter & \num{0.600} & \num{2.261} & \num{-1.339} & \num{0.311} & \num{0.210} & \num{0.527} \\
    \hspace{0.6em}parameter-matched & \num{0.673} & \num{2.307} & \num{-1.153} & \num{0.232} & \num{0.175} & \num{0.311} \\
    \bottomrule
  \end{tabular}
\end{table}

Running the same estimator on measurements from their own seasons, both the policy and the model-based controller kept most of the gain that the true value gave them (Table~\ref{tab:e6_routes}).
The estimated policy kept \num{99}\,\% of this gain in distribution and below the range and \num{89}\,\% above it, and the estimated-parameter \gls{mpc} kept \num{94}, \num{97} and \num{96}\,\%.
Above the range, the band penalty of the estimated-parameter \gls{mpc} was a twelfth of that of the nominal \gls{mpc}.
In absolute terms, the estimated-parameter \gls{mpc} earned \num{0.9} more return per season than \policye in distribution, nearly twice the gain from conditioning.
Beyond the range it earned \num{1.1} to \num{1.3} more, with a fifth to a half of the band penalty of \policye.
Decision latency differed by a factor of about seventy, with a median of \num{31}\,ms per step for the model-based controller against \num{0.4}\,ms for the policy, including its refit.

\subsection{Two coefficients}\label{sec:res_two}
\begin{table}[t]
  \centering
  \footnotesize
  \caption{The paired contrasts fixed before training for the two-coefficient experiment, mean $\pm$ half-width of the 95\,\% confidence interval. The policies \policycover, \policyrad and \policyboth observe the cover heat-transfer coefficient, the radiative heat load or both, and \policyb observes neither; the 24\,h and 12\,h rows give \policyboth receiving the joint estimate under sensor noise from that window. The interaction is the difference of \policyboth from \policyb minus the sum of the differences of \policycover and \policyrad from \policyb; zero means the two add.}
  \label{tab:e9_factorial}
  \setlength{\tabcolsep}{4pt}
  \begin{tabular}{@{}lrr@{}}
    \toprule
    \textbf{Contrast} & \textbf{$\Delta$ return} & \textbf{$\Delta$ profit} \\
    \midrule
    \policycover $-$ \policyb & \num{0.436} $\pm$ \num{0.051} & \num{0.320} $\pm$ \num{0.151} \\
    \policyrad $-$ \policyb & \num{0.064} $\pm$ \num{0.123} & \num{0.021} $\pm$ \num{0.159} \\
    \policyboth $-$ \policyb & \num{0.412} $\pm$ \num{0.113} & \num{0.329} $\pm$ \num{0.112} \\
    \policyboth $-$ \policycover & \num{-0.024} $\pm$ \num{0.108} & \num{0.009} $\pm$ \num{0.113} \\
    interaction & \num{-0.089} $\pm$ \num{0.165} & \num{-0.012} $\pm$ \num{0.201} \\
    \policyboth, 24\,h estimate $-$ \policyboth & \num{-0.006} $\pm$ \num{0.003} & \num{-0.001} $\pm$ \num{0.001} \\
    \policyboth, 12\,h estimate $-$ \policyb & \num{-0.299} $\pm$ \num{0.273} & \num{0.181} $\pm$ \num{0.154} \\
    \bottomrule
  \end{tabular}
\end{table}

As hypothesised, the gain from the cover coefficient largely remained when the radiative heat load varied without being observed (Table~\ref{tab:e9_factorial}).
With both coefficients varying, \policycover kept about 85\,\% of the return gain and two thirds of the profit gain of the single-coefficient experiment, \num{0.320} $\pm$ \num{0.151}\,EUR\,m$^{-2}$ per season.
The same hypothesis was not supported for the radiative heat load, because the difference between \policyrad and \policyb was not significant.
The gain of \policyboth fell short of the sum of the two single-coefficient differences by \num{0.089} $\pm$ \num{0.165}, so additivity was neither confirmed nor rejected.

Both hypotheses on the joint estimate held.
Over 24\,h, its mean error across the two coefficients settled at \num{0.6}\,\% under noise, and receiving it instead of the true values cost \policyboth \num{0.006} $\pm$ \num{0.003} in return, with equivalent profit.
Over 12\,h, the error was \num{0.8}\,\% for the cover coefficient but \num{21.1}\,\% for the radiative heat load, and \policyboth fell \num{0.299} $\pm$ \num{0.273} below \policyb in return.
Its profit was nevertheless \num{0.181} $\pm$ \num{0.154} higher, so the lower return came from a band penalty about \num{0.48} higher.
Without noise, both windows gave the exact values.

\section{Discussion}\label{sec:discussion}

We asked when an \gls{rl} policy for greenhouse climate control gains from being conditioned on the greenhouse's physical coefficients, and how their values can be supplied during operation.
In simulations with the van Henten lettuce greenhouse model~\citep{vanhenten1994thesis}, the gain depended on the coefficient and on how it varied.
Conditioning gave a detectable return gain for only two of the seven coefficients, and for the cover heat-transfer coefficient a profit gain was detected only when the coefficient was fixed within the season.
An online estimate could supply the value, whereas the history policy tested, which received six hours of observations instead, earned less return than \policyb.

The findings rest on paired comparisons: the policies compared were evaluated on the same weather years and coefficient values, the differences were taken per training seed, and the test years were used neither for training nor for checkpoint selection.
Separating return, profit and band penalty showed whether a return gain came from economic performance or from the climate penalties.
The screen was also tested prospectively, on three coefficients predicted before their policies were trained, although all three were predicted to give no gain.

\subsection{The value of context}\label{sec:disc_value}

The regime comparison shows that how long a coefficient keeps its value matters when domain randomisation represents differences between greenhouse structures.
In the fixed regime, lower heating costs accounted for most of the profit gain, with a smaller contribution from crop revenue.
The saving came with more hours below the lower temperature limit, but with a mean violation below it about half that of \policyb (Section~\ref{sec:res_regime}).
Under per-step resampling, the return gain came primarily from a smaller band penalty, and no heating-cost difference was detected.
A persistent coefficient allows decisions throughout the season to account for the same heat-loss property, whereas a resampled coefficient describes only the next transition.
This offers a physical interpretation of the profit contrast favouring the fixed regime, although we did not check it by comparing the heating schedules of \policyc across coefficient values.

The greenhouse studies in Table~\ref{tab:literature} use both sampling regimes, and our experiment compares them while varying one coefficient.
Evidence that the sampling regime changed the profit gain was obtained only for the cover coefficient, and the regime effect in the repeat on the radiative heat load was not significant.
Testing the policies of both regimes with the coefficient fixed within the season showed that the profit gain depended on the training regime even with the test conditions held fixed (Section~\ref{sec:res_regime}).
The training regime also shaped the blind policy, so the profit gain depends on which blind policy serves as baseline.
Against the blind policy trained with per-step resampling, as in three of the four randomising greenhouse studies, it was about 30\,\% as large, whereas the return gain stayed about the same.
For a structural coefficient assumed constant during cultivation, per-season sampling is the closer representation of deployment.

The policy \policyh earned less return than \policyb despite receiving twelve observations from six hours of operation.
The poorer performance of \policyh does not establish that the window contains insufficient information, because the physical estimator identified the cover coefficient to within about one percent over the same six hours, and a policy receiving that estimate kept its gain over \policyb.
Our experiments do not show what limited \policyh.
The two windows need not have carried the same information, because the estimator saw measurements produced under \policye, whereas \policyh saw those produced under its own actions, and the controls shape the temperature difference from which the coefficient is identified.
The input width, representation, training budget and optimisation of \policyh may also have contributed, and sensitivity to additional inputs has been reported for concatenation-based policies~\citep{Beukman2023}.
Robotics studies have successfully inferred context from recent transitions~\citep{Yu2017PreparingFT}, but with adaptation methods that differ from the observation stacking of \policyh.
For example, the module of \citet{kumar2021} is trained to predict a context representation from fifty transitions, whereas \policyh receives the stacked observations directly.
A comparison with an explicitly trained adaptation module could help distinguish these explanations.

The policy \policyc also retained a return gain over \policyb on both tails of the training range.
This extends the in-distribution comparison of context availability~\citep{Benjamins2023} to the four values below and four above the training range, which reach 3.05 and 9.15\,W\,m$^{-2}$\,K$^{-1}$, but not beyond them.
\citet{GRAM} found that policies adapting to inferred context could perform worse than robust policies far outside their training distribution.
Our results are consistent with this finding: \policyh, which must infer the coefficient from its observations, fell furthest below \policyb above the range, whereas \policye, which receives an online estimate fitted to the temperature balance, kept its gain over \policyb there.
An estimate fitted to the known physics may therefore avoid that loss, whatever its cause, at least on the van Henten model and over the tested range.

\subsection{Selecting coefficients for conditioning}\label{sec:disc_screen}

The screen based on controller-mismatch loss classified all seven coefficients consistently with their observed return outcomes.
It measures the return lost by using nominal rather than true coefficients in a feedback controller.
Profit sensitivity under fixed control instead measures how the outcome changes when the controller cannot adjust.
This distinction matters because feedback can compensate for a coefficient error.
Such compensation reduces the gain from supplying the true value, even when the uncontrolled sensitivity is large.
\citet{XU201893} observed such compensation on the same greenhouse model.
Such compensation may also explain why the magnitude of the profit sensitivity separated the two groups only by a narrow margin (Section~\ref{sec:res_screen}).
The screen thus offers a closed-loop alternative to the sensitivity analysis of \citet{vanhenten2003} for selecting which coefficients to supply.

The radiative heat load shows what a screen applied to one coefficient at a time leaves unsettled when two coefficients vary together.
The radiative heat load's screen value was close to the threshold, and its single-coefficient return gain was about a quarter of the cover coefficient's.
When both coefficients varied, the gain from receiving the cover coefficient remained detectable, at about 85\,\% of its return gain in the single-coefficient experiment, whereas the difference from receiving only the radiative heat load was not significant.
Whether the two contributions add remained unresolved, because the interval of the interaction was wider than the radiative heat load's return difference in either experiment.
The screen does not predict how two coefficients interact, and a coefficient close to its threshold, such as the radiative heat load, may not keep a detectable gain when another coefficient varies.

\subsection{Using estimated coefficients}\label{sec:disc_estimate}

With the online estimate, \policyc operated without the true coefficient at a small, detectable reduction in return.
The estimator uses the structure of the model's temperature balance and does not require another policy-training stage.
It also permits estimates beyond the training range of \policyc.
This was useful on the tested tails, where \policye retained a return gain over \policyb.
These results depend on a favourable identification setting, in which the estimator uses the same equations as the simulated plant and only the specified noise is added to its measurements.
In a real greenhouse, an estimated coefficient may also absorb errors in the model or in other coefficients, in particular those of the same balance, such as the radiative heat load for the cover coefficient.

Window length mattered most for coefficients whose effect was absent from part of the measurement record.
The radiative heat load is such a coefficient, because it acts only in daylight.
Under noise, extending the window from twelve to twenty-four hours reduced the estimation error for both the radiation-only and the joint estimate.
In the radiation-only experiment, the estimate from the window of twelve hours was about twenty percent off, and the policy receiving it fell below \policyb, so a poorly identified coefficient cost more return than receiving none.
The temperature balance shows which signals a window must contain, but a sufficient length also depends on excitation, measurement noise and how well jointly estimated coefficients can be separated.

The comparison with \gls{mpc} extends the adaptive-control precedent of \citet{XU201893} by evaluating an estimate in both a learned policy and a model-based controller.
The estimated-parameter MPC achieved higher return than \policye, although each ran the same estimator on measurements from its own season.
Both controllers retained most of the return gain obtained when they received the true coefficient.
The gap was already present with the true coefficient, between the parameter-matched MPC and \policyc (Table~\ref{tab:e6_routes}), so it lies in the controllers rather than in the estimate.
Its sources were not separated, among them the MPC's online planning with the model and the true state, and the architecture and training budget of the policy.
The decision time of the policy was about seventy times shorter, but at a thirty-minute control step neither decision time constrains the application.

\subsection{Implications}\label{sec:disc_implications}

First, coefficients should be selected for conditioning by the return a controller loses without their values.
The screen computes this loss before any policy is trained for the coefficient.
Second, the values of those coefficients can be estimated online from routine measurements, and the temperature balance indicates which measurements the estimate requires and when the record must contain them, such as daylight for the radiative heat load.
Finally, the sampling regime in training should match how long a coefficient persists during cultivation, which for a structural coefficient means once per season.
Policies trained with per-step resampling showed no detectable profit gain from the coefficient even when it was fixed in operation.

The first open question is deployment: our estimator used the plant's own equations, so it is not known whether estimates fitted to records from a real greenhouse keep the control gains found in simulation.
Second, a comparison with a policy trained for the receiving greenhouse would show whether supplying estimates can replace retraining.
Third, it is unclear whether a trained adaptation module would recover what the stacked history did not, given that a window of six hours held enough information for the physical estimator under \policye.
Fourth, whether the gains of several coefficients add or interact when they vary together calls for a more systematic analysis.
Finally, it remains to be shown how coefficients that change on different time scales should be supplied, a direction named for contextual reinforcement learning~\citep{biedenkapp2026}.
The regime experiment covered only the two extremes, a coefficient fixed within the season and one resampled independently at every step, whereas a greenhouse combines fixed structural coefficients with drifting ones, such as the light-use efficiency that \citet{XU201893} re-estimated daily.
A context with both parts, each tracked by an estimator whose window matches its time scale, would connect the two regimes.

\section{Limitations}\label{sec:limitations}

Several limitations bound the findings.
First, we simulated one greenhouse model with one crop.
The method does not depend on either, since the screen, the estimator and the paired comparison apply to any greenhouse model whose state equations contain the coefficient.
The reported gains, errors, windows and threshold are properties of the van Henten model and would have to be measured again on another.
Most findings also rest on the cover heat-transfer coefficient, and the regime effect was not statistically significant for the radiative heat load.
A real greenhouse was not a feasible setting for the comparison, because each policy was trained on the equivalent of a hundred growing seasons.
The paired design also asks every policy to meet the same seasons, weather and coefficient, which is beyond the resources of a greenhouse experiment.
What a real greenhouse can test is the estimator, whose fit to measured records would show how much model error it absorbs.

Second, the profit gain is mainly a heating-energy saving under a crop model that lets a very low night temperature raise simulated dry matter where real growth is inhibited, as do other models of its family~\citep{SUN2025285}.
The temperature band penalises temperatures below 10\,\si{\celsius}, which limits how far a policy can lower the night temperature.
The conditioned policy nevertheless spent more hours below this limit than the blind policy, \num{0.15}\,\si{\celsius} below it on average (Section~\ref{sec:res_regime}), so part of the saving may not hold on a crop model validated below 10\,\si{\celsius}.

Third, every controller received a perfect weather forecast, whereas in another greenhouse-control study a realistic forecast error reduced the operational return by at most two percent~\citep{kuijpers2022}.
It was not examined whether forecast error costs a policy and a model-based controller the same.

Finally, the training and evaluation weather came from one station and ten years, so the findings are established only for the climate the policies were trained on.
Transfer to another location, climate or growing period was outside the scope.
In such a transfer, the weather, the crop calendar and the prices change along with the physics.

\section{Conclusion}\label{sec:conclusion}

In simulations with the van Henten lettuce greenhouse model, conditioning an \gls{rl} policy on a greenhouse coefficient gave a detectable return gain for only two of seven coefficients.
These were the cover heat-transfer coefficient and the radiative heat load, which a screen computed before training ranked highest.
With the cover coefficient fixed within the season, conditioning raised profit by 0.47\,EUR\,m$^{-2}$ per season, mainly through lower heating cost, whereas with per-step resampling it made no statistically significant difference to profit.
With an online estimate from routine measurements in place of the true value, the policy kept this profit within the equivalence margin at a small reduction in return.
A policy that received six hours of past observations instead earned less return than the policy without the coefficient.
The return gain from the cover coefficient also held below and above the training range.
In training, the sampling regime should match how long a coefficient persists during cultivation, because policies trained with per-step resampling showed no detectable profit gain from conditioning even when the coefficient was then fixed.
The coefficients to supply can be selected with the screen before training, and in operation their values can be estimated online from routine measurements.
The next step is to validate the estimator on records from a real greenhouse and then to compare, in control trials, the conditioned policy with one retrained for that greenhouse.

\section*{CRediT authorship contribution statement}
\textbf{G\"{u}rkan Soykan:} Conceptualization, Methodology, Software, Validation, Investigation, Data curation, Writing -- original draft, Visualization.
\textbf{\"{O}nder Babur:} Project administration, Conceptualization, Supervision, Writing -- review \& editing.
\textbf{Qingzhi Liu:} Project administration, Conceptualization, Supervision, Writing -- review \& editing.
\textbf{Bedir Tekinerdogan:} Project administration, Supervision, Writing -- review \& editing.

\section*{Declaration of competing interest}
The authors declare that they have no known competing financial interests or personal relationships that could have appeared to influence the work reported in this paper.

\section*{Acknowledgements}
This publication is part of the project \textit{``Context-Aware Greenhouse World Models for Prediction and Control''} of the research programme \textit{``Small Compute Applications''} which is (partly) financed by the Dutch Research Council (NWO).
This work used the Dutch national e-infrastructure with the support of the SURF Cooperative using grant no.\ EINF-20528.

\appendix
\makeatletter\@addtoreset{table}{section}\@addtoreset{figure}{section}\makeatother
\section{The balances of the lettuce greenhouse model}\label{app:model}

Equation~(\ref{eq:statespace}) integrates the following balances over one control step.
The symbols are those of Section~\ref{sec:model}, and the coefficient values are listed in Table~\ref{tab:model_params}.
The crop gains dry weight by canopy photosynthesis, a saturating function of light and CO$_2$, and loses it by respiration.
The CO$_2$ balance has the supply, the respiration source, the photosynthesis sink, and the exchange with outdoor air through the vents and through leakage.
The energy balance has the heating power, the fraction of the solar radiation that heats the air, and heat loss through the vents and through the cover, the latter proportional to the indoor--outdoor temperature difference.
The vapour balance has the same exchange through vents and leakage and crop transpiration, which is driven by the saturation deficit at air temperature and scaled by canopy closure.
Each balance is divided by a per-area capacity: an effective air height for CO$_2$ and vapour, and a heat capacity of air and construction for temperature.
With the respiration factor and the canopy closure
\begin{equation}
  \rho(X_{\mathrm{T}}) = 2^{0.1 X_{\mathrm{T}} - 2.5}, \qquad \eta(X_{\mathrm{d}}) = 1 - \mathrm{e}^{-c_{\mathrm{pl,d}} X_{\mathrm{d}}},
\end{equation}
the balances are
\begin{align}
  \dot X_{\mathrm{d}} &= c_{\alpha\beta}\,\varphi_{\mathrm{phot}} - c_{\mathrm{resp,d}}\, X_{\mathrm{d}}\, \rho(X_{\mathrm{T}}), \label{eq:vh_d}\\
  \dot X_{\mathrm{c}} &= \frac{1}{c_{\mathrm{cap,c}}} \bigl[ -\varphi_{\mathrm{phot}} + c_{\mathrm{resp,c}}\, X_{\mathrm{d}}\, \rho(X_{\mathrm{T}}) + U_{\mathrm{c}} \nonumber\\
  &\qquad\qquad - (U_{\mathrm{v}} + c_{\mathrm{leak}})(X_{\mathrm{c}} - V_{\mathrm{c}}) \bigr], \label{eq:vh_c}\\
  \dot X_{\mathrm{T}} &= \frac{1}{c_{\mathrm{cap,q}}} \bigl[ U_{\mathrm{q}} - (c_{\mathrm{cap,q,v}}\, U_{\mathrm{v}} + c_{\mathrm{ai,ou}}) \nonumber\\
  &\qquad\qquad \times (X_{\mathrm{T}} - V_{\mathrm{T}}) + c_{\mathrm{rad,q}}\, V_{\mathrm{rad}} \bigr], \label{eq:vh_T}\\
  \dot X_{\mathrm{h}} &= \frac{1}{c_{\mathrm{cap,h}}} \bigl[ \eta(X_{\mathrm{d}})\, c_{\mathrm{v,pl,ai}} \bigl( X_{\mathrm{h}}^{\mathrm{sat}}(X_{\mathrm{T}}) - X_{\mathrm{h}} \bigr) \nonumber\\
  &\qquad\qquad - (U_{\mathrm{v}} + c_{\mathrm{leak}})(X_{\mathrm{h}} - V_{\mathrm{h}}) \bigr], \label{eq:vh_h}
\end{align}
where the gross canopy photosynthesis is a rectangular hyperbola of light and CO$_2$,
\begin{align}
  \varphi_{\mathrm{phot}} &= \eta(X_{\mathrm{d}})\, \frac{c_{\mathrm{rad,phot}} V_{\mathrm{rad}}\, \psi}{c_{\mathrm{rad,phot}} V_{\mathrm{rad}} + \psi}, \\
  \psi &= \bigl( -c_{\mathrm{co2,1}} X_{\mathrm{T}}^{2} + c_{\mathrm{co2,2}} X_{\mathrm{T}} - c_{\mathrm{co2,3}} \bigr) \nonumber\\
  &\qquad \times (X_{\mathrm{c}} - c_{\Gamma}),
\end{align}
and the saturated vapour concentration at air temperature is
\begin{equation}
  X_{\mathrm{h}}^{\mathrm{sat}}(X_{\mathrm{T}}) = \frac{c_{\mathrm{v,1}}}{c_{\mathrm{R}}\,(X_{\mathrm{T}} + c_{\mathrm{T,abs}})} \exp\!\left( \frac{c_{\mathrm{v,2}} X_{\mathrm{T}}}{X_{\mathrm{T}} + c_{\mathrm{v,3}}} \right).
\end{equation}
These are equations (2)--(11) of \citet{vanhenten2003}.
As there, $c_{\mathrm{v,1}}$ is listed in \si{J.m^{-3}}; for $X_{\mathrm{h}}^{\mathrm{sat}}$ to be a concentration in \si{kg.m^{-3}}, its value also carries the unit \si{kg.kmol^{-1}}.
The cover heat-transfer coefficient $c_{\mathrm{ai,ou}}$ and the radiative heat load $c_{\mathrm{rad,q}}$ enter the temperature balance (\ref{eq:vh_T}) only.
Of the outputs $y$ of Equation~(\ref{eq:statespace}), the CO$_2$ concentration in ppm and the relative humidity are converted from the CO$_2$ and vapour states at the air temperature.
Relative humidity uses the Magnus saturation formula and is capped at 100\,\%.
The leakage value is one tenth of van Henten's original \num{7.5e-5}\,\si{m.s^{-1}}, as in the implementations of \citet{vanlaatum2026} and \citet{mallick2025}, and is kept for comparability with these \gls{rl} studies on the model.
\begin{table*}[t]
  \centering
  \footnotesize
  \caption{The coefficients of the van Henten lettuce greenhouse model, with the symbols and nominal values of \citet{vanhenten2003}, except for the leakage coefficient, which is one tenth of van Henten's value.
    The seven marked $^{\dagger}$ are those varied in the experiments; the grid column lists the multipliers of the nominal value that bound each grid and its spacing.}
  \label{tab:model_params}
  \setlength{\tabcolsep}{6pt}
  \begin{tabular}{@{}l p{6.5cm} r l l@{}}
    \toprule
    \textbf{Symbol} & \textbf{Meaning} & \textbf{Value} & \textbf{Unit} & \textbf{Grid} \\
    \midrule
    $c_{\mathrm{v,1}}$ & saturated vapour pressure, coefficient 1 & \num{9348} & \si{J.m^{-3}} & -- \\
    $c_{\mathrm{v,2}}$ & saturated vapour pressure, coefficient 2 & \num{17.4} & -- & -- \\
    $c_{\mathrm{v,3}}$ & saturated vapour pressure, coefficient 3 & \num{239} & \si{\celsius} & -- \\
    $c_{\mathrm{v,4}}$ & saturated vapour pressure, humidity constraint (not used by the dynamics) & \num{10998} & \si{J.m^{-3}} & -- \\
    $c_{\mathrm{R}}$ & gas constant & \num{8314} & \si{J.K^{-1}.kmol^{-1}} & -- \\
    $c_{\mathrm{T,abs}}$ & absolute temperature at \SI{0}{\celsius} & \num{273.15} & \si{K} & -- \\
    $c_{\mathrm{leak}}$$^{\dagger}$ & air leakage through the cover & \num{7.5e-6} & \si{m.s^{-1}} & $\times$0.4--2.5, log \\
    $c_{\mathrm{cap,c}}$$^{\dagger}$ & effective air height of the CO$_2$ balance & \num{4.1} & \si{m} & $\times$0.7--1.6, linear \\
    $c_{\mathrm{cap,h}}$$^{\dagger}$ & effective air height of the vapour balance & \num{4.1} & \si{m} & $\times$0.7--1.6, linear \\
    $c_{\mathrm{cap,q}}$$^{\dagger}$ & heat capacity of the greenhouse air and construction & \num{30000} & \si{J.m^{-2}.K^{-1}} & $\times$0.5--1.5, linear \\
    $c_{\mathrm{cap,q,v}}$$^{\dagger}$ & heat capacity per unit of ventilated air & \num{1290} & \si{J.m^{-3}.K^{-1}} & $\times$0.8--1.2, linear \\
    $c_{\mathrm{ai,ou}}$$^{\dagger}$ & heat transfer through the cover & \num{6.1} & \si{W.m^{-2}.K^{-1}} & $\times$0.5--1.5, linear \\
    $c_{\mathrm{rad,q}}$$^{\dagger}$ & fraction of solar radiation heating the air & \num{0.2} & -- & $\times$0.5--1.5, linear \\
    $c_{\alpha\beta}$ & yield factor & \num{0.544} & -- & -- \\
    $c_{\mathrm{resp,d}}$ & respiration rate, dry matter & \num{2.65e-7} & \si{s^{-1}} & -- \\
    $c_{\mathrm{resp,c}}$ & respiration rate, CO$_2$ produced & \num{4.87e-7} & \si{s^{-1}} & -- \\
    $c_{\mathrm{pl,d}}$ & effective canopy surface & \num{53} & \si{m^{2}.kg^{-1}} & -- \\
    $c_{\mathrm{rad,phot}}$ & light-use efficiency & \num{3.55e-9} & \si{kg.J^{-1}} & -- \\
    $c_{\mathrm{co2,1}}$ & temperature effect on CO$_2$ diffusion, quadratic & \num{5.11e-6} & \si{m.s^{-1}.K^{-2}} & -- \\
    $c_{\mathrm{co2,2}}$ & temperature effect on CO$_2$ diffusion, linear & \num{0.00023} & \si{m.s^{-1}.K^{-1}} & -- \\
    $c_{\mathrm{co2,3}}$ & temperature effect on CO$_2$ diffusion, constant & \num{0.000629} & \si{m.s^{-1}} & -- \\
    $c_{\Gamma}$ & CO$_2$ compensation point & \num{5.2e-5} & \si{kg.m^{-3}} & -- \\
    $c_{\mathrm{v,pl,ai}}$ & canopy transpiration mass-transfer coefficient & \num{0.0036} & \si{m.s^{-1}} & -- \\
    \bottomrule
  \end{tabular}
\end{table*}

Table~\ref{tab:model_economics} lists the prices and penalty weights of the reward of Equation~(\ref{eq:reward}) and van Henten's hard constraints.
\begin{table}[t]
  \centering
  \footnotesize
  \caption{Prices, climate bands and penalty weights of the reward of Equation~(\ref{eq:reward}). The CO$_2$ price is van Henten's 1992 value converted to euro, and the energy and lettuce prices are those of \citet{vanlaatum2026}. Van Henten's own hard constraints were 6.5--40\,\si{\celsius} and relative humidity at most 90\,\%~\citep{vanhenten1994thesis}.}
  \label{tab:model_economics}
  \setlength{\tabcolsep}{3pt}
  \begin{tabular}{@{}l l r l@{}}
    \toprule
    \textbf{Term} & \textbf{Symbol} & \textbf{Value} & \textbf{Unit} \\
    \midrule
    lettuce price (dry weight) & $c_{\mathrm{pri,2}}$ & \num{22.285} & \si{EUR.kg^{-1}} \\
    heating energy price & $c_{\mathrm{q}}$ & \num{0.1281} & \si{EUR.kWh^{-1}} \\
    CO$_2$ price & $c_{\mathrm{co2}}$ & \num{0.1906} & \si{EUR.kg^{-1}} \\
    \addlinespace
    \textbf{Band} & \textbf{Range} & \textbf{$w$ below} & \textbf{$w$ above} \\
    \midrule
    CO$_2$ & 500--1\,600\,ppm & \num{5e-5} & \num{5e-5} \\
    temperature & 10--20\,\si{\celsius} & \num{3e-3} & \num{5e-3} \\
    relative humidity & $\le 80$\,\% & -- & \num{7e-4} \\
    \bottomrule
  \end{tabular}
\end{table}

\section{Training, evaluation and controller settings}\label{app:config}

Table~\ref{tab:sac_config} lists the training configuration and protocol shared by every policy.
The copy at the end of training was also a candidate for selection.
Under the per-season regime, the validation-year return used for selection is averaged over the lowest, middle and highest training values.
Under the per-step regime, the coefficient is resampled at every step, so there is no fixed value to evaluate at, and the three values are replaced by two seeded random sequences of draws, identical for every candidate.
\begin{table}[t]
  \centering
  \footnotesize
  \caption{Training configuration shared by every policy and the training protocol.}
  \label{tab:sac_config}
  \setlength{\tabcolsep}{4pt}
  \begin{tabular}{@{}p{2.9cm} p{\dimexpr\columnwidth-2.9cm-2\tabcolsep\relax}@{}}
    \toprule
    \textbf{Setting} & \textbf{Value} \\
    \midrule
    algorithm & soft actor--critic (Stable-Baselines3) \\
    actor and critic networks & two hidden layers of 128 units, ReLU \\
    learning rate & \num{5e-3}, decaying linearly to zero \\
    replay buffer & \num{100000} transitions \\
    learning starts after & \num{17460} steps \\
    batch size & \num{1024} \\
    target smoothing $\tau$ & \num{0.005} \\
    discount $\gamma$ & \num{0.95} \\
    entropy coefficient & automatic \\
    updates & one gradient step per environment step \\
    exploration noise & Gaussian, $\sigma = 0.05$ on the normalised action \\
    observation normalisation & running mean and variance, clipped at 10 \\
    parallel environments & 1 \\
    \addlinespace
    training budget & \num{192000} environment steps (100 seasons) \\
    checkpoints & every \num{19200} steps \\
    reported policy & checkpoint with the highest mean return on the validation years \\
    seeds & 100--109 (main); 0--4 (pilot) \\
    \bottomrule
  \end{tabular}
\end{table}

Over the last 19\,200 steps, the mean validation return of the policies trained on the cover coefficient changed by between \num{0.00} and \num{0.05} (Fig.~\ref{fig:learning_curves}), at most an eighth of the return gain from conditioning in the same regime.
This change was still detectable for two policies, \policyb under the per-season regime and \policyc under the per-step regime.

Under the per-season regime, each policy was evaluated once per evaluation value and year, and the model-based controllers at every grid value.

The model-based controllers of Section~\ref{sec:controllers} solve their optimisation by multiple shooting, with the planned states and controls as decision variables, using the IPOPT solver~\citep{wachter2006} through CasADi~\citep{andersson2019}.
The soft constraints on the climate bands keep every solve feasible, and there is no terminal cost.
The scenario \gls{mpc} allows each of its five scenarios to violate the bands, penalised as in the reward, and makes one plan for all five rather than a plan that branches once the value is revealed.

\section{The four pre-training screens}\label{app:screens}

The screens of Section~\ref{sec:screen} share the plant, the weather window and the notation $\bar c$, $c_{\pm}$, $\delta$ and $R_{c}(\kappa)$.
The weather window is ten days from day 39 of 2014, measured outdoors at the Bleiswijk greenhouse rather than at KNMI station 344, which supplies the training and evaluation years.
The eight representative states are snapshots taken at evenly spaced times along one season run on the nominal plant under a grower heuristic that heats to 10\,\si{\celsius} at night and 14\,\si{\celsius} by day, as in van Henten's model-validation experiments, vents above 80\,\% humidity and supplies CO$_2$ in daylight.
Let $\mathcal{S}$ be the eight representative states and $\mathcal{U}$ the 125 constant controls, five equally spaced levels per actuator from zero to its upper bound.
Let $P_{c}(u)$ be the ten-day profit under a fixed control target $u$, which the rate limits reach within five steps, on the plant whose coefficient is $c$, and $\kappa_{c,j}(s)$ the $j$-th actuator of the first control of the \gls{mpc} $\kappa_{c}$ at state $s$.
Let $R^{H}_{c}(s, u)$ be the return of holding $u$ for $H = 12$ steps from $s$ under coefficient $c$, and $u_{\mathrm{mid}}$ the control that holds every actuator at the midpoint of its range.
The four screens are defined as follows.
\begin{itemize}
  \item[(a)] \emph{Profit sensitivity}: the relative change in ten-day profit per relative change in the coefficient under the fixed control,
    \begin{equation}
      S_{\mathrm{a}} = \frac{P_{c_+}(u_{\mathrm{mid}}) - P_{c_-}(u_{\mathrm{mid}})}{2\delta\,\lvert P_{\bar c}(u_{\mathrm{mid}})\rvert}. \label{eq:screen_a}
    \end{equation}
    It is signed, negative for a coefficient that lowers profit when raised.
  \item[(b)] \emph{Control shift}: how far the first control of the parameter-matched \gls{mpc} moves between the two perturbed plants, as a fraction of each actuator's range and averaged over the representative states,
    \begin{equation}
      S_{\mathrm{b}} = \frac{1}{3\lvert\mathcal{S}\rvert}\sum_{s \in \mathcal{S}}\sum_{j=1}^{3}
        \frac{\lvert \kappa_{c_+,j}(s) - \kappa_{c_-,j}(s) \rvert}{u_j^{\max} - u_j^{\min}}. \label{eq:screen_b}
    \end{equation}
  \item[(c)] \emph{Controller-mismatch loss}: Equation~(\ref{eq:screen_c}), the return lost by planning with the nominal value instead of the true one, averaged over the two perturbed plants.
  \item[(d)] \emph{Decision regret}: at each representative state, the return under the true coefficient of the best constant control minus that of the control that was best under the nominal coefficient, $u^{\star}_{\bar c}(s) = \arg\max_{u \in \mathcal{U}} R^{H}_{\bar c}(s, u)$,
    \begin{equation}
      \begin{split}
        S_{\mathrm{d}} = \frac{1}{2\lvert\mathcal{S}\rvert}\sum_{s \in \mathcal{S}}\sum_{c \in \{c_-, c_+\}}
          \Bigl[ &\max_{u \in \mathcal{U}} R^{H}_{c}(s, u) \\
          &- R^{H}_{c}\bigl(s, u^{\star}_{\bar c}(s)\bigr) \Bigr]. \label{eq:screen_d}
      \end{split}
    \end{equation}
    It is computed without any optimiser or feedback.
\end{itemize}
Table~\ref{tab:e4_screens} gives the values of the four screens for the seven coefficients and the realised return gap on the validation and test years.
\begin{table*}[t]
  \centering
  \footnotesize
  \caption{The four pre-training screens of the seven coefficients and the realised return gap \policyc $-$ \policyb on the validation and on the test years (mean $\pm$ half-width of the 95\,\% confidence interval). The validation-year gaps of the four coefficients without a dagger set the rule's threshold; $^{\dagger}$~marks the three predicted before their policies were trained. Rows are ordered by $S_c$; the horizontal line is the threshold. Screens (c) and (d) are in return per ten days, (a) is a signed relative sensitivity, (b) is in normalised control units; a factor under a header is the unit of its column. Spearman rank correlation of each screen with the test-year gap: (a) \num{-0.07}, (b) \num{0.79}, (c) \num{0.71}, (d) \num{0.32}.}
  \label{tab:e4_screens}
  \setlength{\tabcolsep}{5pt}
  \begin{tabular}{@{}lrrrrrr@{}}
    \toprule
    & \textbf{(a) $S_a$} & \textbf{(b) $S_b$} & \textbf{(c) $S_c$} & \textbf{(d) $S_d$} & \textbf{Gap, validation years} & \textbf{Gap, test years} \\
    & $\times 10^{-2}$ & $\times 10^{-3}$ & & $\times 10^{-4}$ & & \\
    \midrule
    $c_{\mathrm{ai,ou}}$ & \num{-1.05} & \num{9.9} & \num{0.265} & \num{16.9} & \num{0.318} $\pm$ \num{0.089} & \num{0.516} $\pm$ \num{0.138} \\
    $c_{\mathrm{rad,q}}$ & \num{0.86} & \num{2.1} & \num{0.051} & \num{0.4} & \num{0.142} $\pm$ \num{0.119} & \num{0.123} $\pm$ \num{0.078} \\
    \midrule
    $c_{\mathrm{cap,q,v}}$$^{\dagger}$ & \num{-0.85} & \num{0.3} & \num{0.025} & \num{4.8} & \num{-0.049} $\pm$ \num{0.075} & \num{-0.039} $\pm$ \num{0.050} \\
    $c_{\mathrm{cap,q}}$$^{\dagger}$ & \num{-0.31} & \num{5.1} & \num{0.017} & \num{0.0} & \num{0.008} $\pm$ \num{0.152} & \num{0.040} $\pm$ \num{0.175} \\
    $c_{\mathrm{cap,h}}$$^{\dagger}$ & \num{0.00} & \num{4.8} & \num{0.015} & \num{0.3} & \num{-0.031} $\pm$ \num{0.067} & \num{0.023} $\pm$ \num{0.087} \\
    $c_{\mathrm{leak}}$ & \num{-0.00} & \num{0.1} & \num{0.002} & \num{0.0} & \num{-0.039} $\pm$ \num{0.100} & \num{-0.054} $\pm$ \num{0.119} \\
    $c_{\mathrm{cap,c}}$ & \num{0.11} & \num{3.3} & \num{-0.000} & \num{1.8} & \num{0.002} $\pm$ \num{0.143} & \num{-0.020} $\pm$ \num{0.128} \\
    \bottomrule
  \end{tabular}
\end{table*}

{\renewcommand{\thetable}{E.\arabic{table}}\renewcommand{\theHtable}{E.\arabic{table}}\setcounter{table}{0}\begin{table*}[t]
  \centering
  \footnotesize
  \caption{Climate-band violations on the in-distribution values: hours outside the band, mean violation per control step over the season (steps inside the band counting as zero) and the mean seasonal maximum violation, each in the band's own unit (ppm, \si{\celsius}, percentage points of relative humidity), averaged over seasons. The bands are kept separate because one step can violate two of them at once.}
  \label{tab:bands}
  \setlength{\tabcolsep}{4pt}
  \begin{tabular}{@{}lrrrrrrrrr@{}}
    \toprule
    & \multicolumn{3}{c}{\textbf{CO$_2$ (ppm)}} & \multicolumn{3}{c}{\textbf{temperature (\si{\celsius})}} & \multicolumn{3}{c}{\textbf{relative humidity (percentage points)}} \\
    \cmidrule(lr){2-4}\cmidrule(lr){5-7}\cmidrule(lr){8-10}
    & hours & mean & \shortstack[r]{mean\\seasonal max} & hours & mean & \shortstack[r]{mean\\seasonal max} & hours & mean & \shortstack[r]{mean\\seasonal max} \\
    \midrule
    \policyb & \num{61} & \num{1.11} & \num{85.8} & \num{71} & \num{0.03} & \num{3.2} & \num{291} & \num{0.38} & \num{6.6} \\
    \policyh & \num{29} & \num{0.83} & \num{84.7} & \num{144} & \num{0.06} & \num{2.9} & \num{270} & \num{0.43} & \num{6.3} \\
    \policyc & \num{60} & \num{0.96} & \num{73.4} & \num{158} & \num{0.04} & \num{2.6} & \num{325} & \num{0.36} & \num{5.4} \\
    \policye & \num{60} & \num{0.96} & \num{73.2} & \num{158} & \num{0.04} & \num{2.6} & \num{324} & \num{0.35} & \num{5.4} \\
    nominal MPC & \num{195} & \num{0.36} & \num{47.3} & \num{347} & \num{0.13} & \num{2.3} & \num{482} & \num{0.52} & \num{5.3} \\
    scenario MPC & \num{59} & \num{0.31} & \num{46.3} & \num{144} & \num{0.04} & \num{2.3} & \num{289} & \num{0.28} & \num{6.1} \\
    parameter-matched MPC & \num{10} & \num{0.29} & \num{46.7} & \num{16} & \num{0.01} & \num{2.0} & \num{121} & \num{0.11} & \num{5.4} \\
    estimated-parameter MPC & \num{367} & \num{0.30} & \num{46.8} & \num{606} & \num{0.01} & \num{2.0} & \num{876} & \num{0.14} & \num{5.4} \\
    \bottomrule
  \end{tabular}
\end{table*}
}
\setcounter{table}{1}

\section{The physical estimator}\label{app:estimator}

For one coefficient $c$, let $e_k = \omega_{\mathrm{T}} [F_{\mathrm{T}}(x_k, u_k, v_k; c) - x_{k+1,\mathrm{T}}]$ be the weighted residuals of Equation~(\ref{eq:estimator}) over a window of $W$ transitions and $j_k = \partial e_k / \partial c$ their derivatives.
The standard deviation in $\omega_{\mathrm{T}}$ is bounded below by $10^{-12}$, so that a window of constant temperature does not divide by zero.
The derivatives are exact, computed by algorithmic differentiation of the integrator.
The Gauss--Newton update is
\begin{equation}
  \Delta c = -\frac{\sum_k e_k\, j_k}{\sum_k j_k^{2}},
\end{equation}
applied from the previous window's estimate.
The iterate is kept inside $[0.05\,\bar c, 20\,\bar c]$ of the nominal value $\bar c$, and the iteration stops after 20 steps or when the update falls below $10^{-8}$ of the current value.
The standard error is $\sqrt{\sigma^{2} / \sum_k j_k^{2}}$ with $\sigma^{2} = \sum_k e_k^{2} / (W - 1)$.
Because each prediction starts from the measured previous state, the fit is an equation-error method.
Measurement noise in the regressor biases the estimate, upward for an exchange coefficient.
The bias grows as the signal shrinks, and the standard error does not report it.
The standard error is also only a local approximation, because noise in one measured temperature enters two consecutive residuals and the formula treats the residuals as independent.

For two coefficients, the same residuals are minimised over both at once.
With the columns of the sensitivity matrix $J$ scaled by the nominal values, the update solves the normal equations $(J^{\mathsf T} J)\,\Delta = -J^{\mathsf T} e$.
The solution $\Delta$ is relative, so each coefficient changes by its nominal value times its component of $\Delta$.
The ratio of the largest to the smallest singular value of $J$ measures how well the window separates the two coefficients.
Above a ratio of $10^{8}$, the step is taken in the least-squares sense and the estimate is flagged as rank-deficient.
A Levenberg--Marquardt term keeps a poorly conditioned window from diverging.
It starts at $10^{-9}$; when a step fails to reduce the residual, it is raised to at least $10^{-6}$ and multiplied by ten, for at most six attempts per iteration.
The covariance of the two estimates, relative to their nominal values, is $\sigma^{2} (J^{\mathsf T} J)^{+}$ with $W - 2$ degrees of freedom, under the same local approximation.
The pseudo-inverse drops the directions beyond the same ratio of $10^{8}$, and a coefficient with a component in a dropped direction is given an infinite standard error.

The estimated-parameter \gls{mpc} refits the coefficient after every step, but rebuilding its optimisation problem is the costly operation.
It therefore re-plans with the new value at most every 24 steps and only if the estimate has moved by more than 2\,\% since the last rebuild.
In between, it plans with the last value built.
The policy \policye, by contrast, receives each new estimate at once.

Decision latency is the median time per step from observation to action, measured on the same machine for every controller; for \policye it is the sum of the median policy time and the median estimator overhead.

\section{Climate-band violations}\label{app:bands}

Table~\ref{tab:bands} reports the three band measures for every controller on the in-distribution values.
Of the eight controllers, the estimated-parameter \gls{mpc} spent the most hours outside every band, yet its mean violation of each band was among the smallest.
Hours outside a band are therefore not a measure on their own.
A controller that stays at a band edge crosses it by small amounts many times, so the hours reward staying just inside the band and hide how far it strays.

\bibliographystyle{elsarticle-harv}
\bibliography{references}

\end{document}